\documentclass{article}

\usepackage[eandd,final]{neurips_2026}

\usepackage[utf8]{inputenc} 
\usepackage[T1]{fontenc}    
\usepackage[hyperfootnotes=false]{hyperref} 
\usepackage{url}            
\usepackage{booktabs}       
\usepackage{amsfonts}       
\usepackage{nicefrac}       

\usepackage{tabularx}
\usepackage{array}
\usepackage{wrapfig}

\usepackage{microtype}      
\usepackage{xcolor}         
\usepackage{amsmath}
\usepackage{amssymb}
\usepackage{graphicx}
\usepackage{subcaption}
\usepackage{placeins}

\hypersetup{pdftitle={NanoFold: Designing Reproducible Protein Structure Benchmarks through Principled Sampling}, pdfauthor={Chris Hayduk and Krithik Ramesh}}

\title{NanoFold: Designing Reproducible Protein Structure Benchmarks through Principled Sampling}

\author{%
  Chris Hayduk\textsuperscript{*} \\
  OpenAI \\
  San Francisco, CA \\
  \texttt{chrishayduk@openai.com}
  \And
  Krithik Ramesh\textsuperscript{*} \\
  Lyra Labs \\
  Cambridge, MA \\
  \texttt{krithik@lyralabs.ai}
}

\begin{document}

\maketitle

\begin{center}
\small
\textsuperscript{*}Denotes equal contribution.\par
\medskip
\begingroup
\hypersetup{pdfborder={0 0 0}}
\href{https://huggingface.co/datasets/ChrisHayduk/nanofold-public}{\includegraphics[height=1.6em]{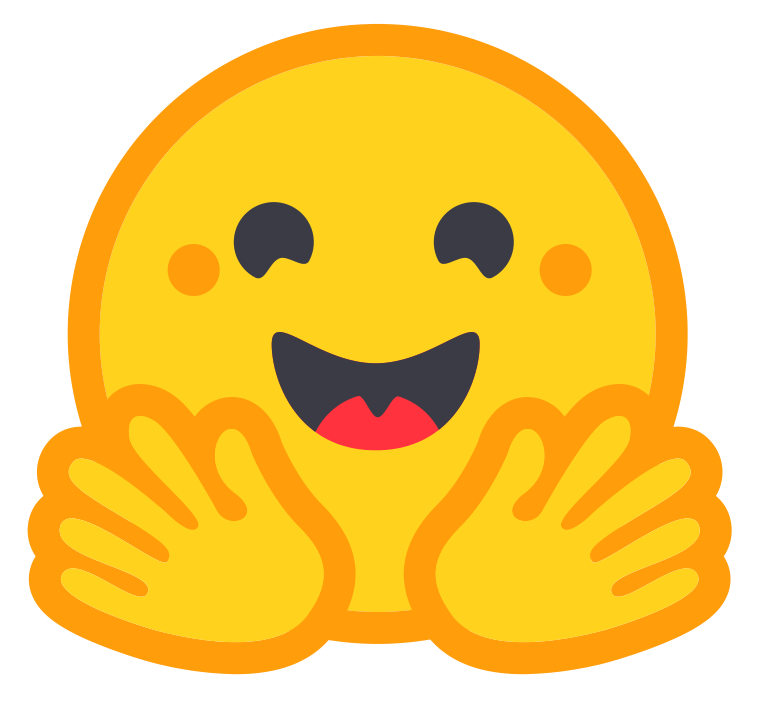}}
\hspace{1.3em}
\href{https://github.com/ChrisHayduk/nanoFold-Competition/tree/744e5ef80975ae9e313be84864421b7c21d979a7/experiments/neurips-2026}{\includegraphics[height=1.6em]{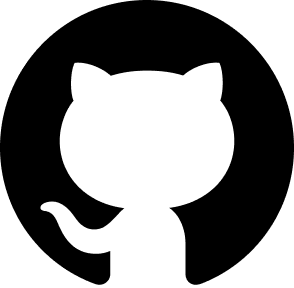}}
\endgroup
\end{center}

\begin{abstract}
Protein structure prediction has advanced rapidly, supported by a flourishing ecosystem of open-source AlphaFold (AF)-style systems. Isolating which architectural and training choices drive these gains, however, remains difficult. Production-scale training is computationally prohibitive and not reproducible outside well-resourced labs, and the public training corpora carry structural biases that compound in parameter- and compute-constrained regimes. To address these gaps, we introduce \textbf{NanoFold}, a compact, fixed-data benchmark for AF-style training studies, paired with a training codebase designed for controlled head-to-head comparison. NanoFold defines three tracks with held-out test labels, each targeting a distinct question: a \textit{limited} track for sample efficiency, a \textit{research large} track for whether early gains persist under additional optimization, and an \textit{unlimited} track for best achievable performance under the fixed data budget. The train, validation, and test partition keeps MMseqs2 sequence clusters and PDB entries disjoint across splits to prevent leakage, and stratifies on structural metadata to keep distributions comparable, yielding
$10{,}000$ training, $1{,}000$ public-validation, and $1{,}000$ sealed-hidden chains. We verify the construction along multiple axes, including structural feature distributions, sequence-family coverage, and protein foundation model embeddings, alongside a randomization study over $1{,}000$ alternative valid splits, showing that NanoFold is well-distributed across each axis and statistically typical among valid splits. Using NanoFold, we run experiments across training regimes and model scales up to 94M-parameter AF2-style and 368M-parameter AF3-style architectures, and find that the benchmark is learnable but unsaturated, scales predictably with budget, and separates training primitives. NanoFold makes architectural and training research in protein structure prediction more transparent, comparable, and reproducible at a compute-accessible scale.
\end{abstract}

\section{Introduction}
AF-style protein structure prediction has become a steady source of new
open-source systems, with OpenFold~\cite{ahdritz2024openfold},
ESMFold~\cite{lin2023evolutionary}, Boltz-1 and
Boltz-2~\cite{wohlwend2024boltz, passaro2025boltz2},
Chai-1~\cite{chai2024chai}, Protenix~\cite{protenix2025}, and the ongoing
OpenFold3 effort~\cite{aqlab2025openfold3} all building on the public
releases of AlphaFold2~\cite{jumper2021highly} and
AlphaFold3~\cite{abramson2024accurate}. Each of these varies architecture,
training curriculum, optimization, and data pipeline simultaneously, so
when one outperforms another, attributing the gain to a specific design
choice is rarely tractable. The field accumulates systems faster than it
accumulates understanding of which choices generalize, even as protein
structure prediction continues to anchor active programs in drug
discovery~\cite{sadybekov2023computational}, protein
engineering~\cite{huang2016coming, watson2023rfdiffusion}, and structural
biology more broadly~\cite{baek2021rosettafold, jumper2021highly}. Closing
this gap requires controlled experimentation that the field has not yet
been able to support at accessible scale.

Full-scale AF-style training is expensive to repeat when comparing
architectural or training changes, motivating experiments with smaller
models and subsets of the public training data. OpenFold reports
approximately 50{,}000 GPU-hours for its reproduction of
AlphaFold2~\citep{ahdritz2024openfold}, while ScaleFold reduces AF2
pretraining to roughly ten hours of wall-clock time by distributing the
workload across 2{,}080 NVIDIA H100 GPUs~\citep{scalefold2024}. Substantial
compute requirements also appear in generative biomolecular modeling,
with NVIDIA's Proteina-Complexa using multi-stage training curricula
totaling hundreds of thousands of A100-80GB
GPU-hours~\citep{proteinaComplexa2026}. Even at the lab level, the
AlQuraishi group's AF3 reproduction has been in development for over
eighteen months and is currently a research
preview~\cite{aqlab2025openfold3}, putting attribution studies that need
multiple from-scratch runs out of reach for nearly all groups. The
subsampling route fails for different reasons. The public corpora used to
train AF-style models contain pervasive structure that random splits do
not respect, including sequence-cluster homology, repeated constructs,
alternate crystal forms, and same-experiment chains. Small-scale models
are demonstrably more sensitive to data composition than their
large-scale counterparts~\cite{sorscher2022beyond}, so a reduced
subsample of a biased corpus carries the same biases at lower count and
surfaces them more sharply. A useful small-scale testbed therefore
requires several things solved together: leakage-controlled splits,
stratification that keeps the splits distributionally comparable, a sealed
evaluation set that does not decay under leaderboard pressure, and a
reference training codebase so that comparisons across different groups
are actually controlled rather than confounded by implementation
differences. No existing resource addresses this combination, leaving the
small-data, small-parameter regime for AF-style training as a setting
where the field has not been able to do controlled science.

\begin{figure}[!t]
\centering
\includegraphics[width=\linewidth]{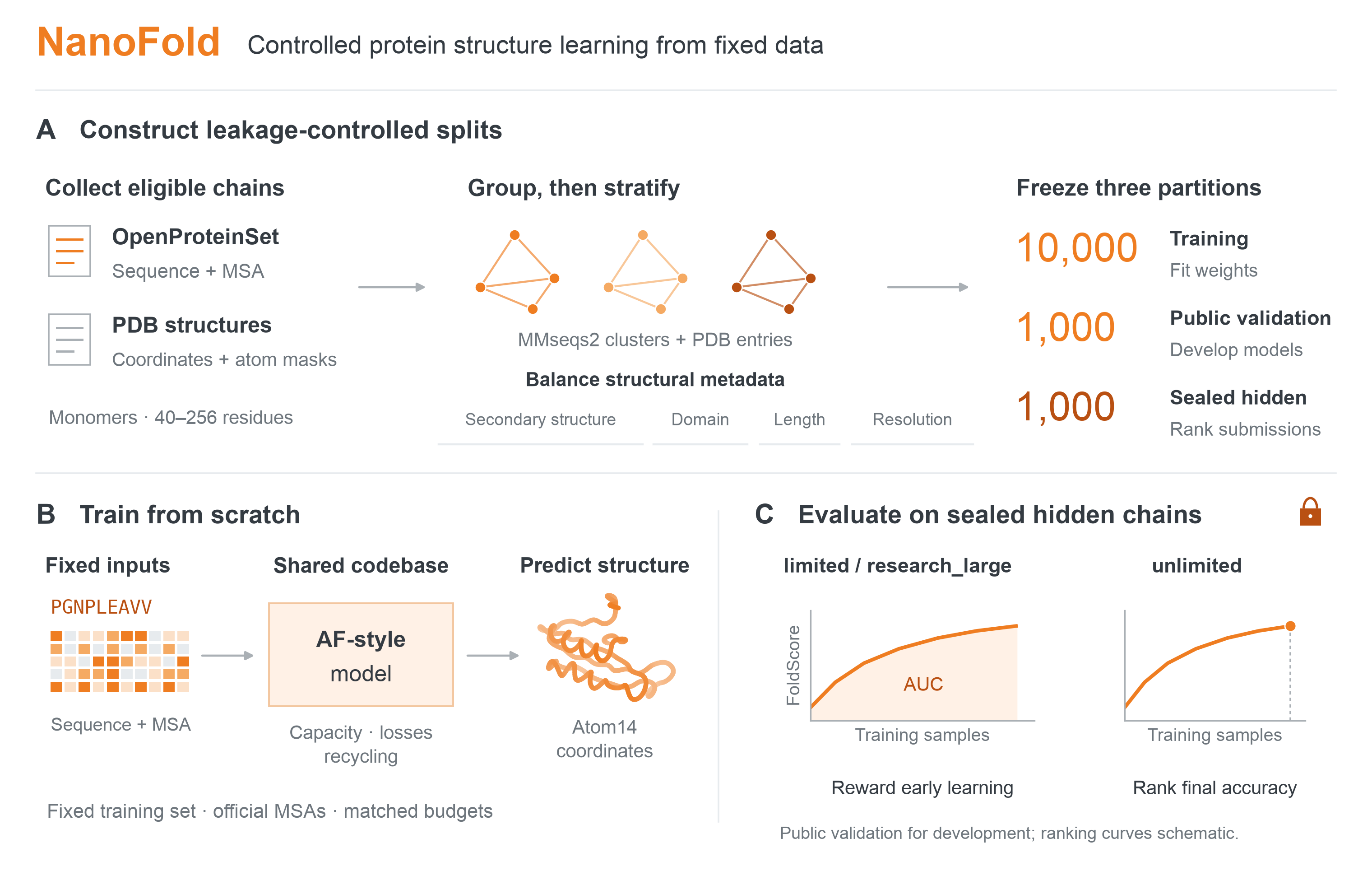}
\caption{\textbf{NanoFold overview.} NanoFold builds a leakage-controlled
OpenProteinSet-derived source pool, balances train/public/hidden splits
over structural metadata, and evaluates AF-style models under fixed-data,
sealed-hidden tracks.}
\label{fig:hero_fig}
\end{figure}

NanoFold is our attempt at this combined construction. It pairs a
deliberately constructed training corpus, drawn from
OpenProteinSet~\cite{ahdritz2024openproteinset}, with a multi-track
evaluation protocol and a reference training codebase, enabling the same
modeling question to be asked under matched data and matched
implementation at three distinct levels of training compute. Using
NanoFold, we show that AF-style training produces meaningful structural
learning at parameter and data scales an order of magnitude below any
prior study, and that ablation behaviors at these scales replicate
findings observed in production-scale models.

\paragraph{Contributions.} We summarize our contributions as follows.
\begin{itemize}
\item A small-scale, leakage-aware, fixed-data benchmark for studying
architectural and training choices in AF-style protein structure models,
organized into three sealed-evaluation tracks (10{,}000 training, 1{,}000
public-validation, and 1{,}000 sealed-hidden chains) at increasing compute
budgets.
\item A split construction protocol that enforces
MMseqs2~\cite{steinegger2017mmseqs2} cluster and PDB-entry disjointness,
stratifies on structural metadata from CATH~\cite{sillitoe2021cath},
SCOPe~\cite{chandonia2022scope}, and ECOD~\cite{cheng2014ecod}, and is
verified through a randomization study over 1{,}000 alternative valid
splits, providing a reusable template for dataset construction in
computational biology.
\item A reference codebase of AF-style baselines and ablations supporting
controlled architectural comparison under matched data and matched
implementation.
\item Empirical evidence that AF-style training learns meaningful
structural representations at parameter and data scales below any prior
study, and that ablation behaviors at these scales recover findings
observed in production-scale models.
\end{itemize}

\section{Related Work}
Community-scale blind assessment is the dominant evaluation regime for
protein structure prediction, with CASP~\cite{casp15, casp16} on
unsolved targets, CAMEO~\cite{cameo} on weekly PDB releases, and
PXMeter~\cite{pxmeter2026} on shared downstream tasks for finished open
AF-style systems. ProteinNet~\cite{alquraishi2019proteinnet} provides
earlier standardized data, and AlphaFold DB~\cite{varadi2022alphafold}
contributes predicted structures as a resource rather than a labeled
benchmark. These resources evaluate trained models and address what
gains have been achieved rather than what drives them. NanoFold inherits
the sealed-test-set practice but redirects it toward attribution at
scales where architectural studies are practical to run from scratch.

Open-source releases have made AF-style training reproducible.
OpenFold~\cite{ahdritz2024openfold} and
OpenProteinSet~\cite{ahdritz2024openproteinset} provide an AlphaFold2
reproduction and redistributable corpus; Boltz-1 and
Boltz-2~\cite{wohlwend2024boltz, passaro2025boltz2},
Chai-1~\cite{chai2024chai}, Protenix~\cite{protenix2025}, and
OpenFold3~\cite{aqlab2025openfold3} extend the open release model to
AF3-style biomolecular modeling; and ScaleFold~\cite{scalefold2024} and
MegaFold~\cite{megafold2025} reduce wall-clock training cost. None of
these by itself provides a controlled testbed for architectural study.
NanoFold builds on this infrastructure but inverts the optimization
target. Existing systems work reduces the cost of a fixed recipe;
NanoFold fixes the regime so different recipes can be compared.

The integrity of such comparisons depends on the data itself, where
avoiding sequence and structural leakage between training and evaluation
has been a long-standing concern. Sequence
clustering~\cite{steinegger2017mmseqs2, fu2012cdhit} and time-based
PDB-deposition cutoffs, used in AlphaFold2's CASP14-cutoff
training~\cite{jumper2021highly} and Protenix's wwPDB pre-2021
cutoff~\cite{protenix2025}, are the standard tools. Adjacent benchmark
efforts including the Therapeutic Data Commons~\cite{tdc2021},
MoleculeNet~\cite{wu2018moleculenet}, and the Open Graph
Benchmark~\cite{hu2020ogb} have made dataset audits and explicit split
scaffolds standard at release; within structural biology, however,
splits are usually reported as design choices rather than verified
statistically. NanoFold extends this with a verification protocol
combining metadata-balance audits, ESM2-based embedding coverage
diagnostics, and a conditional randomization study against 1{,}000
alternative valid splits, on top of MMseqs2 cluster and PDB-entry
disjointness. To our knowledge, this combination has not previously been
applied to protein structure benchmark construction.

\section{The NanoFold Benchmark}
\label{sec:benchmark}

NanoFold is a fixed-data benchmark for studying how architectural and
training choices affect protein structure learning. It provides a shared
prediction task, training corpus, reference codebase, and evaluation
protocol, allowing different methods to be compared under controlled
conditions. We first introduce the prediction task and its data objects,
then define the scoring procedure, and finally describe the training
tracks. Section~\ref{sec:data} explains how the dataset is constructed
and how its statistical properties are assessed. Appendix~\ref{app:glossary}
defines the terminology and notation used throughout the paper.

\subsection{Task and prediction contract}
\label{subsec:task}

Each NanoFold example corresponds to one \emph{protein chain}: an ordered
sequence of amino-acid residues together with experimentally resolved
atomic coordinates. These coordinates come from the Protein Data Bank
(PDB), an archive of experimentally determined
structures~\citep{wwpdb2019pdb,burley2021rcsb}. A PDB entry can contain
multiple chains, but NanoFold predicts one chain at a time. The model
receives that chain's amino-acid sequence and features derived from a
provided \emph{multiple sequence alignment} (MSA). An MSA aligns related
protein sequences, supplying evolutionary information about which
residues are conserved or vary together~\citep{jumper2021highly}.

The prediction target uses the \emph{atom14} representation, which assigns
up to 14 non-hydrogen atom positions to each
residue~\citep{jumper2021highly,ahdritz2024openfold}. A binary mask
identifies atoms with resolved experimental coordinates, allowing
supervision and evaluation to account for missing observations. For a
chain of length $L$, the model produces an $L \times 14 \times 3$
coordinate array. Every method uses this same prediction interface, so
comparisons do not depend on model-specific output formats.

Formally, each chain $x$ has length $L_x$, residue identities
$a_{1:L_x}$, MSA features $m_x$, and atom14 supervision
\[
    y_x = \{Y_x, M_x\},
    \qquad
    Y_x \in \mathbb{R}^{L_x \times 14 \times 3},
    \qquad
    M_x \in \{0,1\}^{L_x \times 14},
\]
where $Y_x$ contains atom14 coordinates and $M_x$ is the resolved-atom
mask. A model $f_\theta$ returns
$\widehat{Y}_x = f_\theta(a_{1:L_x}, m_x) \in
\mathbb{R}^{L_x \times 14 \times 3}$, supplied to the scorer as a
floating-point tensor \texttt{pred\_atom14} of shape $(B,L,14,3)$ per
batch, where $B$ is the batch size and $L$ is the padded chain length.

All tracks share 10{,}000 training chains, 1{,}000 public-validation
chains, and 1{,}000 sealed-hidden chains. The training set is used to fit
model parameters, while public validation supports development and model
selection. Official ranking uses the sealed-hidden set, whose reference
coordinates are withheld from participants. This separation allows
researchers to iterate against a public development set while reserving
an independent set for final assessment.

\subsection{Structural accuracy and FoldScore}
\label{subsec:scoring}

We evaluate predicted structures using FoldScore, NanoFold's
CASP-inspired aggregate structure metric~\citep{casp15,casp16}.
FoldScore combines global fold accuracy, local atomic agreement,
backbone and dihedral consistency, and steric plausibility. Its
components include high-accuracy global distance agreement over
C$\alpha$ atoms (GDT\_HA)~\citep{zemla2003lga}, local distance agreement
(lDDT)~\citep{mariani2013lddt}, contact-area agreement
(CAD)~\citep{olechnovic2013cad}, local-environment and side-chain accuracy
(SG, SC), backbone and local-distance consistency (BB, DipDiff), and
MolProbity-style clash validation~\citep{chen2010molprobity}. For a
single chain, the weighted combination is
\[
\begin{aligned}
\mathrm{FoldScore}
= {} & 0.25 \cdot \mathrm{GDT\_HA}_{C\alpha} \\
&+ 0.09375 \cdot
    \left(
    \mathrm{lDDT}_{\mathrm{atom14}}
    + \mathrm{CAD}_{aa}
    + \mathrm{SG}
    + \mathrm{SC}
    \right) \\
&+ 0.125 \cdot
    \left(
    \mathrm{Clash}
    + \mathrm{BB}
    + \mathrm{DipDiff}
    \right).
\end{aligned}
\label{eq:foldscore}
\]
Component metrics are also reported alongside FoldScore to show which
aspects of structural quality drive an improvement.

FoldScore adapts the structure-based components of CASP assessment to
NanoFold's common coordinate-prediction interface~\citep{casp15,casp16}.
Unlike a ranking based on per-target z-scores over competing submissions,
it assigns a score that does not depend on which other methods enter the
benchmark. Components requiring additional outputs, such as submitted
confidence estimates (ASE), or specialized crystallographic evaluation
(reLLG) are excluded from the prediction contract. The retained
components are combined using fixed weights, renormalized over the
supported subset.

\subsection{Tracks and training rules}
\label{subsec:tracks}

The three training tracks address complementary questions
(Table~\ref{tab:tracks}). The \texttt{limited} track asks which methods
acquire useful structural information most quickly. The
\texttt{research\_large} track asks whether early advantages persist with
additional optimization. These fixed-budget tracks rank methods using
the area under their hidden FoldScore learning curves, rewarding
structural accuracy achieved throughout training. The
\texttt{unlimited} track asks what final performance is achievable from
the same fixed training corpus and ranks methods by final hidden
FoldScore. The tracks differ in training budget and ranking rule while
retaining the same data, prediction interface, and scoring procedure.

\begin{table}[!htbp]
\centering
\caption{\textbf{NanoFold tracks.} All tracks share the same training
corpus, validation splits, prediction contract, and training rules.
Fixed-budget tracks are ranked by hidden FoldScore AUC to reward early
acquisition of useful geometry; the unlimited track is ranked by final
hidden FoldScore.}
\label{tab:tracks}
\small
\setlength{\tabcolsep}{4pt}
\begin{tabularx}{\linewidth}{@{}ll>{\raggedright\arraybackslash}X>{\raggedright\arraybackslash}X@{}}
\toprule
Track & Sample budget & Rank metric & Scientific question \\
\midrule
\texttt{limited} & 240{,}000 & Hidden FoldScore AUC & Which methods learn fastest? \\
\texttt{research\_large} & 960{,}000 & Hidden FoldScore AUC & Do gains persist with more optimization? \\
\texttt{unlimited} & Unrestricted & Final hidden FoldScore & What is the best fixed-data final performance? \\
\bottomrule
\end{tabularx}
\end{table}

For fixed-budget tracks, models are evaluated at checkpoints indexed by
cumulative samples $0 < s_1 < \cdots < s_K \leq B$, where $B$ is the
track budget. Letting $F_k$ denote mean hidden FoldScore at checkpoint
$k$, the learning-curve score is
\[
    \mathrm{AUC}_{\mathrm{FoldScore}}
    =
    \frac{1}{B}
    \sum_{k=1}^{K-1}
    \frac{F_k + F_{k+1}}{2}
    (s_{k+1}-s_k).
\label{eq:foldscore_auc}
\]

The training rules keep these comparisons controlled. Models train from
scratch using the fixed public training set and official MSA features.
Templates, external structure data, and external MSA generation are
excluded from official runs. The accompanying \emph{minAlphaFold2}
codebase provides a reduced AF2-style reference implementation for
studying capacity, training objectives, and recycling.
\emph{Recycling} refers to feeding intermediate predictions back through
the network for refinement; it is distinct from increasing the number
of network blocks~\citep{jumper2021highly}. These shared resources make
it possible to study individual modeling choices under matched
experimental conditions.

\section{Dataset Construction}
\label{sec:data}

The benchmark described in Section~\ref{sec:benchmark} requires training
and evaluation sets that support meaningful comparison. Closely related
chains should not appear across different splits, and differences in
structural composition should not dominate the measured performance.
NanoFold constructs its dataset in three steps: identify eligible chains,
group related chains into assignment units, and balance the resulting
splits across structural metadata. We then assess the construction using
metadata comparisons, embedding-space coverage, and alternative valid
allocations.

\subsection{Source pool and eligibility}
\label{subsec:source}

All splits are drawn from a common source pool assembled from OpenFold
and OpenProteinSet assets~\citep{ahdritz2024openfold,ahdritz2024openproteinset}
together with experimental PDB
coordinates~\citep{wwpdb2019pdb,burley2021rcsb,westbrook2022pdbx}.
OpenProteinSet supplies chain metadata, duplicate-chain mappings, and
precomputed MSAs derived from UniRef90~\citep{suzek2015uniref}, while
structure files supply atomic coordinates and resolved-atom masks.
Structural and domain annotations from CATH, SCOPe, and ECOD provide
metadata for balancing the
splits~\mbox{\citep{sillitoe2021cath,chandonia2022scope,cheng2014ecod}}. Fixing
these resources in advance gives every participant the same
evolutionary inputs and experimental supervision.

Eligibility checks restrict the pool to examples that can be represented
and processed consistently. Selected chains contain between 40 and 256
residues and use the 20 standard amino acids. When experimental
resolution is reported, it must be at most $3.0$\AA{}. Chains must also
have the required feature assets and support successful alignment
between the input sequence and experimental coordinates, including
sufficient coverage and valid C$\alpha$ coordinates for atom14
projection. These checks define a common, processable single-chain
prediction task.

\subsection{Split construction}
\label{subsec:split_construction}

NanoFold assigns related chains together rather than sampling each chain
independently. Let $\mathcal{C}$ denote the eligible chains. We construct
a graph $G=(\mathcal{C},E)$ in which chains are connected if they share
an MMseqs2 sequence cluster or a PDB
entry~\citep{steinegger2017mmseqs2,wwpdb2019pdb}. The sequence clustering
uses 30\% identity and 80\% coverage settings, while PDB grouping
captures dependencies among chains from the same deposited structure.
Each connected component forms an indivisible assignment unit: selected
chains belonging to that unit cannot be distributed across different
splits. This controls leakage through the relationships encoded by the
sequence clusters and PDB entries.

Grouping related chains does not, by itself, ensure that the splits have
comparable composition. An otherwise valid allocation could produce an
evaluation set containing systematically longer chains, different
secondary structures, or lower-resolution coordinates than the training
set. We therefore group assignment units by secondary-structure category,
domain category, chain-length bin, and resolution bin before allocation.
This procedure, known as \emph{stratification}, balances the selected
splits across these metadata categories. For an assignment unit $u$, the
stratum is $z(u)=(\mathrm{secondary}(u),\mathrm{domain}(u),
\mathrm{length\_bin}(u),\mathrm{resolution\_bin}(u))$.
The metadata guide dataset construction; they are not supplied to models
as additional prediction inputs or scoring labels.

The resulting dataset contains $|T|=10{,}000$ training chains,
$|V_{\mathrm{pub}}|=1{,}000$ public-validation chains, and
$|V_{\mathrm{hid}}|=1{,}000$ sealed-hidden chains. Public training and
validation manifests are fixed before the hidden set is generated.
Units containing any public training or validation chain are excluded
from hidden selection, and the remaining selection is matched to the
public splits over the balancing metadata. Hidden reference coordinates
and associated labels remain under maintainer control. This preserves a
separate ranking set while keeping its intended evaluation regime
comparable to public validation.

\subsection{Statistical verification}
\label{subsec:verification}

We assess the construction along three complementary axes: metadata
balance, embedding-space coverage, and sensitivity to alternative valid
allocations.

\paragraph{Metadata balance.}
First, metadata-balance diagnostics compare the distributions of
structural categories, chain lengths, and resolution across the source
pool and selected splits. For each categorical balancing field $b$, let
$p_S^b$ denote the empirical distribution of split $S$ over its buckets,
and $p_{\mathcal{U}}^b$ the corresponding distribution over the eligible
disjoint-unit source pool. Jensen--Shannon divergence (JSD), total
variation distance (TV), and maximum bin deviation summarize these
differences (Appendix~\ref{app:formulas}). These diagnostics test whether
the splits are compositionally comparable along the dimensions used
during construction. Table~\ref{tab:split_balance} reports the maximum
discrepancy across the four audited fields: the largest pairwise JSD is
$7.66 \times 10^{-4}$, and the largest pairwise maximum bin deviation
is $0.70$ percentage points.

\begin{table}[!htbp]
\centering
\small
\setlength{\tabcolsep}{3pt}
\renewcommand{\arraystretch}{1.08}
\begin{tabularx}{\linewidth}{@{}
>{\raggedright\arraybackslash}X
>{\raggedleft\arraybackslash}p{0.16\linewidth}
>{\raggedleft\arraybackslash}p{0.13\linewidth}
>{\raggedleft\arraybackslash}p{0.20\linewidth}
@{}}
\toprule
Comparison &
Max JSD $(\times 10^{-3})$ &
Max TV $(\times 10^{-3})$ &
Max bin deviation $(\times 10^{-3})$ \\
\midrule
Train vs.\ source pool        & 0.012 & 0.68 & 0.48 \\
Public val.\ vs.\ source pool & 0.68  & 9.6  & 6.8  \\
Hidden val.\ vs.\ source pool & 0.44  & 4.4  & 3.4  \\
\midrule
Train vs.\ public val.        & 0.77  & 9.1  & 6.5  \\
Train vs.\ hidden val.        & 0.57  & 4.6  & 3.1  \\
Public vs.\ hidden val.       & 0.56  & 11.0 & 7.0  \\
\bottomrule
\end{tabularx}
\caption{\textbf{Split-comparability diagnostics.} Maxima across
secondary-structure class, domain-architecture class, length bin, and
resolution bin.}
\label{tab:split_balance}
\end{table}

\begin{figure}[!htbp]
\centering
\includegraphics[width=\linewidth]{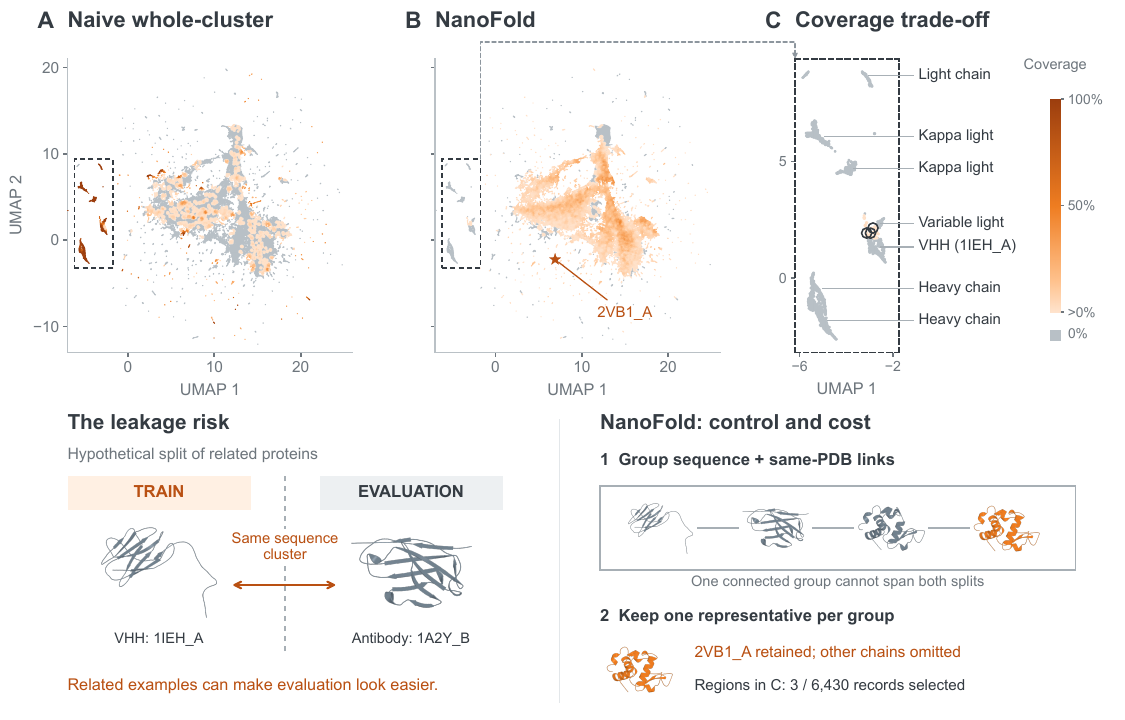}
\caption{\textbf{Training coverage and the leakage-control trade-off.}
(A,B) The seed-0 naive whole-cluster comparator and NanoFold on the same
ESM2 mean-embedding UMAP~\citep{lin2023evolutionary,mcinnes2018umap} of
125{,}322 source records, with 10{,}289 and 10{,}000 training records,
respectively. Orange intensity is the training fraction among each point's
100 nearest source records, including itself and distance ties; both maps
use identical neighborhoods and a shared linear scale. Gray denotes zero.
(C) Enlarged NanoFold coverage of seven immunoglobulin-rich regions.
Open circles mark three selected records; the star in B marks the retained
lysozyme 2VB1\_A outside these regions.
\textit{Lower left:} a hypothetical split illustrates how related structures
across training and evaluation can compromise assessment of generalization,
motivating homology-aware splits~\citep{alquraishi2019proteinnet}. The depicted
assignments are illustrative, not observed leakage in either sampler.
\textit{Lower right:} NanoFold groups sequence-cluster and same-PDB links
transitively so that connected components cannot span splits, then retains
one representative per component. Experimental structure cartoons illustrate
a verified path: 1IEH\_A and 1A2Y\_B share a sequence cluster; 1A2Y\_B and
1A2Y\_C share an antibody--lysozyme complex; 1A2Y\_C and 2VB1\_A share
another sequence cluster. The dominant regional clusters belong to a
66{,}922-candidate component represented by 2VB1\_A. The additional
one-representative rule produces the coverage cost: across these regions,
NanoFold selects 3/6{,}430 records and the comparator 6{,}262/6{,}430
(60.9\% of comparator training). The effect on model rankings remains
unmeasured. Counts describe the original source-record archive, distinct
from the 75{,}102-chain quantitative-coverage cohort; UMAP is descriptive.}
\label{fig:esm2_umap}
\end{figure}

\paragraph{Embedding-space coverage.}
Second, embedding-space analysis examines aspects of sequence variation
that coarse metadata categories may miss. We represent eligible chains
using mean-pooled ESM2 embeddings
$\phi(x)\in\mathbb{R}^{1280}$~\citep{lin2023evolutionary} and compare
their neighborhoods using cosine distance. Nearest-training distances
and coverage statistics quantify how the selected splits occupy this
representation space. A shared UMAP
projection~\citep{mcinnes2018umap} provides a qualitative visualization
of the selected chains within the broader source pool
(Figure~\ref{fig:esm2_umap}); quantitative diagnostics support the
coverage analysis.

Public and hidden validation have median nearest-training distances of
$0.0283$ and $0.0288$, respectively, with $76.0\%$ and $75.6\%$ of
examples lying within their local 50-neighbor radius of a training
example. The densest density decile of the source pool receives
$0.09\%$ of training chains. Quantile breakdowns and coarse-cluster
occupancy at $K=100$ and $K=200$ appear in
Tables~\ref{tab:nearest_train} and~\ref{tab:cluster_coverage}.

\paragraph{Conditional randomization.}
Third, a conditional randomization study compares the committed split
with $B=1{,}000$ alternative allocations generated under the same
construction constraints. These alternatives preserve the eligibility
rules, assignment-unit restrictions, target split sizes, reserve, and
balancing procedure. Comparing the committed split with this reference
distribution tests whether its observed properties are typical of valid
allocations or depend strongly on one particular selection. The
committed split lies inside the central randomized range on every
diagnostic. Within this analysis, public-validation nearest-training
$p_{50}$ is $0.0208$ versus a randomized median of $0.0217$, and
$K=100$ touched-cluster mass is $0.9082$ versus $0.9076$
(Appendix~\ref{app:randomization_protocol}). Together, the three
analyses assess metadata balance, coverage, and allocation sensitivity,
providing an empirical basis for using the dataset in controlled model
comparisons.

\section{Experiments}
\label{sec:experiments}

We use NanoFold to ask whether a deliberately small, leakage-controlled benchmark can reveal the same kinds of training behavior that motivate large-scale AF-style development. All runs train from scratch on the 10{,}000-chain public training split, evaluate on the 1{,}000-chain public-validation split, and use no hidden labels. Unless otherwise stated, runs use an effective batch size of 8, train for 30{,}000 optimizer steps, corresponding to 240{,}000 training samples, and evaluate public-validation FoldScore every 3{,}000 optimizer steps. Full hyperparameters and run definitions are given in Appendix~\ref{app:paper_experiment_protocol}.

\subsection{Model size and recycling}
\label{subsec:experiments_scaling}

\begin{figure}[t]
\centering
\includegraphics[width=\linewidth]{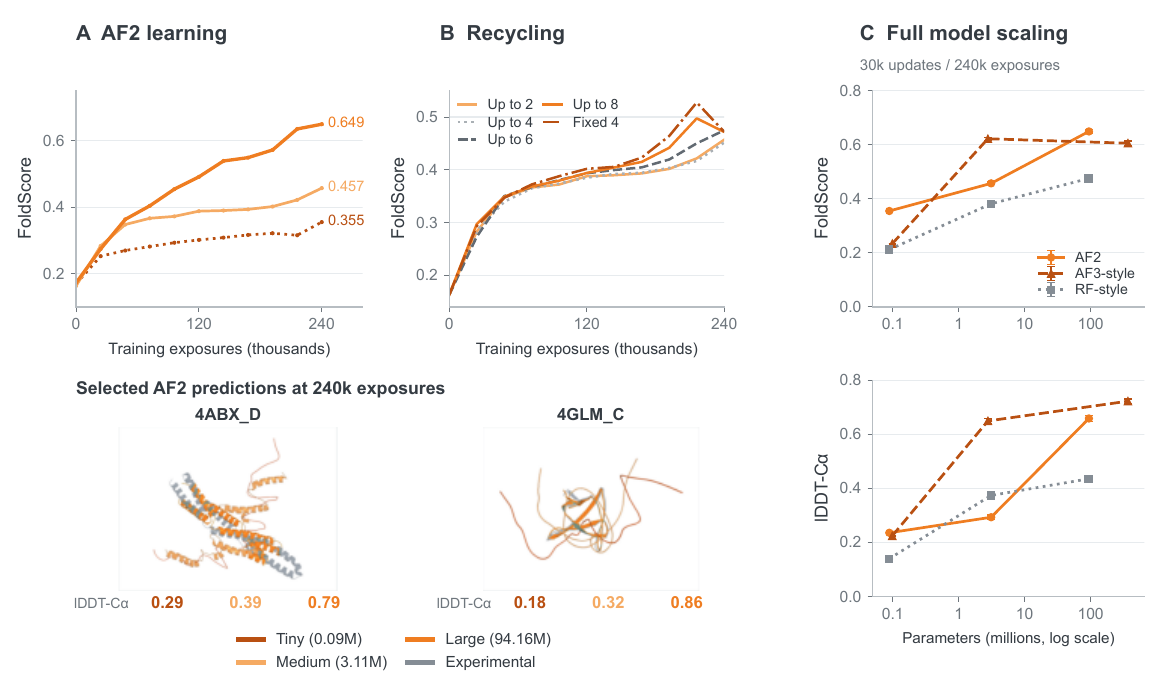}
\caption{\textbf{Learning, recycling, and model scaling.}
(A) AF2-style learning curves. (B) Medium-model recycling policies. (C) Native FoldScore and lDDT-C$\alpha$ for scratch-trained AF2-style, Protenix-based AF3-style, and clean-room RFdiffusion-style models~\citep{jumper2021highly,protenix2025,watson2023rfdiffusion} at 30{,}000 updates and 240{,}000 training exposures. All panels use the same 1{,}000 validation chains. Panel C error bars show 95\% target-bootstrap intervals from 10{,}000 replicates, excluding training-seed uncertainty. AF3 uses one inference draw per chain; RF averages five. Lines connect observations without fitting scaling laws. The lower-left overlays align AF2 predictions to experimental C$\alpha$ coordinates, with lDDT-C$\alpha$ below. Examples are selected, not random. 4ABX\_D has high Tiny/Medium RMSD; 4GLM\_C has minimum Medium RMSD among visually filtered $\beta$-class candidates.}
\label{fig:scale_recycle}
\end{figure}

Larger AF2-style models achieve higher accuracy under the same 240{,}000-example training budget (Figure~\ref{fig:scale_recycle}A). Tiny, Medium, and Large reach public-validation FoldScores of 0.355, 0.457, and 0.649. The curves average over all 1{,}000 validation chains. The selected structure overlays show how predictions change for two individual proteins.

Recycling feeds predictions back through the network, allowing further refinement with the same parameters. For the Medium model, increasing the maximum sampled training cycles from two to eight raises FoldScore from 0.457 to 0.472. Using four cycles throughout training and evaluation also reaches 0.472 (Figure~\ref{fig:scale_recycle}B).

Figure~\ref{fig:scale_recycle}C compares all three sizes of each model family after 30{,}000 updates. RFdiffusion-style FoldScore rises from 0.212 to 0.381 to 0.475. AF3-style FoldScore reaches 0.234, 0.622, and 0.606, while lDDT-C$\alpha$ increases from 0.224 to 0.649 to 0.722. The larger AF3-style model therefore improves local backbone accuracy while scoring lower than Medium on the composite FoldScore. Each model has one training seed. These comparisons hold training exposures fixed, but computational costs and training recipes differ across families.

\subsection{Training ablations}
\label{subsec:experiments_ablation_signal}

Figure~\ref{fig:ablations_combined}(a) in Appendix~\ref{app:core_results} compares recycling and loss changes in the Medium AF2-style model. Backbone frame-aligned point error (FAPE) measures positional errors in residue-local coordinate frames. The AF2-default policy caps these errors at 10\AA{} in 90\% of training batches~\citep{jumper2021highly}. Removing this cap throughout training raises FoldScore from 0.457 to 0.484. Fixed-four recycling alone reaches 0.472.

Keeping the initial loss throughout training, without the late fine-tuning loss phase, lowers FoldScore to 0.400 even though lDDT-C$\alpha$ improves from 0.293 to 0.413. Combining this change with fixed-four recycling and unclamped backbone FAPE reaches 0.504 FoldScore and 0.534 lDDT-C$\alpha$, the highest FoldScore among these Medium-model runs. The combined result cannot establish which interaction caused the improvement because the experiment does not test every combination of the three changes.

The clamping sweep in Figure~\ref{fig:ablations_combined}(b) further separates the loss policies. Choosing clamping independently for each example, as in OpenFold~\citep{ahdritz2024openfold}, gives FoldScores of 0.455 and 0.457 at 90\% and 50\% clamping, close to the batchwise default of 0.457. A deterministic 90/10 mixture of clamped and unclamped losses scores 0.424, and removing the cap only during fine-tuning scores 0.419. Fully unclamped backbone FAPE performs best in this sweep at 0.484.

\section{Discussion}

NanoFold is a dataset for isolating how architectural and training choices affect protein structure prediction. It builds on earlier efforts to standardize protein datasets and account for homology during evaluation, including ProteinNet~\citep{alquraishi2019proteinnet}. NanoFold combines fixed training and evaluation splits, defined training budgets, and reference implementations so researchers can compare changes to a model without rebuilding the dataset or evaluation procedure.

The experiments show that NanoFold supports comparisons across AF2-style, AF3-style, and RFdiffusion-style models. Within the Medium AF2-style model, changing recycling and the training loss changes validation accuracy without increasing the parameter count. The AF3-style results also show why several metrics are needed. The Large model achieves higher lDDT-C$\alpha$ than Medium, while Medium achieves higher FoldScore. Reporting component metrics alongside the aggregate helps identify which aspects of a prediction improve and which remain inaccurate.

The current dataset contains single-chain examples ranging from 40 to 256 residues. Some chains originate from complexes, but their interaction partners are not included in the prediction task. The sampling procedure also affects which protein families are represented. Grouping chains through sequence-cluster and same-PDB relationships reduces opportunities for leakage across splits, while retaining one representative per connected group reduces coverage of heavily connected families. Figure~\ref{fig:esm2_umap} illustrates this trade-off in immunoglobulin-rich regions. These coverage differences should be considered when using NanoFold to study a particular protein family.

Future work could extend NanoFold to protein complexes and protein--ligand systems, allowing architectural comparisons on interaction prediction tasks addressed by models such as AlphaFold3~\citep{abramson2024accurate}. These extensions would require examples that retain interacting partners, split rules that account for related proteins and ligands, and evaluation measures for interface accuracy and ligand placement. They would make it possible to study how architectural choices affect both the structures of individual proteins and their interactions with other molecules.

\section{Conclusion}
\label{sec:conclusion}

NanoFold provides shared methodological infrastructure for
AlphaFold-style research. By treating dataset construction as a verified
statistical object and pairing it with sealed-evaluation tracks at three
compute budgets, the benchmark gives the field a common substrate for
measuring and comparing modeling progress. We hope it accelerates
iteration and attribution in protein structure prediction, and that its
construction methodology informs benchmark design across computational
biology where leakage and biological dependency are persistent
obstacles.

\paragraph{Data and code availability.} The public training and validation data are available on \href{https://huggingface.co/datasets/ChrisHayduk/nanofold-public}{Hugging Face (\texttt{ChrisHayduk/nanofold-public})}. Code and training configurations for the AF3-style and RFdiffusion-style experiments are available on \href{https://github.com/ChrisHayduk/nanoFold-Competition/tree/744e5ef80975ae9e313be84864421b7c21d979a7/experiments/neurips-2026}{GitHub (revision \texttt{744e5ef})}.

\begin{ack}
We thank OpenAI for providing Codex credits to carry out this work and Lyra Labs for providing the compute used to run the experiments.
\end{ack}

\bibliographystyle{plainnat}
\bibliography{references}

\appendix

\section{Technical appendices and supplementary material}

\subsection{Supplementary Dataset Details}
\label{app:dataset_details}

\subsubsection{Diagnostic formulas}
\label{app:formulas}

This appendix gives the exact diagnostics used in Section~\ref{subsec:verification}. For a categorical metadata field with bucket set $\mathcal{B}$, let $p_S(b)$ be the empirical fraction of chains in split $S$ that fall in bucket $b \in \mathcal{B}$, and let $p_R(b)$ be the corresponding reference distribution, either the eligible source pool or another split. We report Jensen--Shannon divergence,
\[
    \mathrm{JSD}(p_S, p_R)
    =
    \frac{1}{2}\mathrm{KL}(p_S \,\|\, m)
    +
    \frac{1}{2}\mathrm{KL}(p_R \,\|\, m),
    \qquad
    m = \frac{1}{2}(p_S + p_R),
\]
with zero-probability terms omitted in the usual way. We also report total variation distance,
\[
    \mathrm{TV}(p_S, p_R)
    =
    \frac{1}{2}\sum_{b \in \mathcal{B}} |p_S(b)-p_R(b)|,
\]
and maximum bin deviation,
\[
    \Delta_{\max}(p_S, p_R)
    =
    \max_{b \in \mathcal{B}} |p_S(b)-p_R(b)|.
\]
The embedding-space diagnostics use cosine distance in the 1280-dimensional ESM2 mean-embedding space. For chain $x$, the nearest-train distance is
\[
    r_T(x) = \min_{t \in T} d_{\cos}(\phi(x), \phi(t)),
\]
where $T$ is the public training split and $\phi(x)$ is the mean-pooled ESM2 embedding. To normalize for local density, let $\rho_k(x)$ be the distance from $x$ to its $k$th nearest neighbor in the eligible source pool, excluding $x$ itself. The density-normalized gap is
\[
    g_{T,k}(x) = \frac{r_T(x)}{\rho_k(x)}.
\]
Coverage at a local radius is reported as
\[
    C_k(S;\alpha) = \frac{1}{|S|}\sum_{x \in S}\mathbf{1}\{r_T(x) \leq \alpha \rho_k(x)\},
\]
with $\alpha \in \{1,2\}$ in the reported tables. Coarse-region coverage clusters ESM2 embeddings into $K$ regions and reports both the fraction of clusters touched by a split and the fraction of source-pool mass contained in touched clusters.

\subsubsection{Conditional randomization protocol}
\label{app:randomization_protocol}

The randomization analysis compares the committed public split against alternative valid splits drawn under the same constraints. Each randomized split preserves the official candidate universe, chain eligibility filters, unit-level assignment, PDB-entry disjointness, MMseqs2 cluster disjointness, target train and public-validation sizes, hidden-sized reserve, and the same stratification fields used by the committed allocator. For a statistic $Q$, the reported empirical percentile is
\[
    \widehat{P}_{\leq}(Q_{\mathrm{obs}})
    =
    \frac{1}{B}
    \sum_{b=1}^{B}
    \mathbf{1}\{Q_b \leq Q_{\mathrm{obs}}\},
    \qquad B = 1000.
\]
This is a conditional randomization check, not a claim that NanoFold is an IID sample from all protein space. The null distribution is the set of valid splits under the same construction rules. The purpose is to verify that the committed split is not an unusually easy, unusually hard, or unusually unbalanced draw from its own design procedure.

\begin{table}[t]
\centering
\caption{\textbf{Nearest-train coverage in ESM2 embedding space.} Cosine distances in the 1280-dimensional ESM2 mean-embedding space, with density-normalized gap $g_{T,50}(x) = r_T(x)/\rho_{50}(x)$.}
\label{tab:nearest_train}
\begin{tabular}{lrrrrrr}
\toprule
& \multicolumn{3}{c}{Nearest-train distance} & \multicolumn{3}{c}{Density-normalized gap ($k=50$)} \\
\cmidrule(lr){2-4} \cmidrule(lr){5-7}
Set & p50 & p90 & p95 & p50 & Within $\rho_{50}$ & Within $2\rho_{50}$ \\
\midrule
Non-train pool      & 0.0348 & 0.0851 & 0.1050 & 1.090 & 0.414 & 0.731 \\
Public validation   & 0.0283 & 0.0584 & 0.0771 & 0.894 & 0.760 & 0.996 \\
Hidden validation   & 0.0288 & 0.0666 & 0.0844 & 0.897 & 0.756 & 0.996 \\
\bottomrule
\end{tabular}
\end{table}

\begin{table}[t]
\centering
\caption{\textbf{Coarse ESM2 cluster occupancy.} Fraction of clusters touched by each split, and source-pool mass covered, at $K=100$ and $K=200$ regions.}
\label{tab:cluster_coverage}
\begin{tabular}{lcccc}
\toprule
& \multicolumn{2}{c}{$K = 100$} & \multicolumn{2}{c}{$K = 200$} \\
\cmidrule(lr){2-3} \cmidrule(lr){4-5}
Split & Clusters & Mass & Clusters & Mass \\
\midrule
Train               & 0.850 & 0.867 & 0.830 & 0.826 \\
Public validation   & 0.660 & 0.779 & 0.590 & 0.699 \\
Hidden validation   & 0.650 & 0.788 & 0.590 & 0.707 \\
\bottomrule
\end{tabular}
\end{table}

\paragraph{Conditional randomization.}
Finally, the committed NanoFold split is compared against alternative valid splits drawn under the same official constraints. We generate $B = 1{,}000$ alternative public train and public-validation splits respecting the same candidate universe, sequence-cluster disjointness, PDB-entry disjointness, train and validation sizes, hidden-sized reserve, and stratification fields. For a diagnostic statistic $Q$, the empirical percentile $\widehat{P}_{\leq} = \frac{1}{B} \sum_b \mathbf{1}\{Q_b \leq Q_{\mathrm{obs}}\}$ places the committed split within the distribution of valid randomized alternatives. Table~\ref{tab:randomization} reports the comparison. Across every diagnostic, the committed split lies inside the central randomized range and improves on the randomized median in coverage measures, with nearest-train p50 of $0.0208$ versus randomized $0.0217$, p95 of $0.0580$ versus $0.0627$, public-validation coverage at $\rho_{50}$ of $0.6550$ versus $0.6416$, and $K = 100$ touched-cluster mass of $0.9082$ versus $0.9076$.

\begin{table}[t]
\centering
\caption{\textbf{Conditional randomization diagnostics.} Committed public split compared with $1{,}000$ alternative valid splits sampled under the same official constraints. Lower is better for JSD and nearest-train distance; higher is better for coverage measures.}
\label{tab:randomization}
\begin{tabular}{lrrrr}
\toprule
Metric & Observed & Random p05 & Random p50 & Random p95 \\
\midrule
Public max JSD ($\times 10^{-3}$)         & 0.70  & 0.42 & 0.42 & 0.42 \\
Public val.\ nearest-train p50            & 0.0208 & 0.0209 & 0.0217 & 0.0224 \\
Public val.\ nearest-train p95            & 0.0580 & 0.0580 & 0.0627 & 0.0683 \\
Public val.\ coverage at $\rho_{50}$      & 0.6550 & 0.6176 & 0.6416 & 0.6657 \\
Non-train coverage at $\rho_{50}$         & 0.5497 & 0.5434 & 0.5481 & 0.5519 \\
$K=100$ touched-cluster mass              & 0.9082 & 0.8933 & 0.9076 & 0.9138 \\
\bottomrule
\end{tabular}
\end{table}

\subsubsection{Standard disjoint-cluster baseline}
\label{app:cluster_baseline}

The whole-cluster baseline in Figure~\ref{fig:esm2_umap} is a deliberately simpler alternative to the official allocator. It samples disjoint MMseqs/PDB-connected units into train and validation splits without the official density-aware and structural balancing procedure. This baseline is useful because it satisfies the same high-level leakage constraint but does not actively control how limited split budgets are distributed across the eligible protein universe. The figure overlays both procedures on the same UMAP coordinates and fixed-grid hex bins. Gray points show the broader OpenProteinSet/PDB universe, while colored hexes show exact-unique records per UMAP bin for the selected split. The comparison demonstrates that disjointness alone is insufficient: a standard whole-cluster procedure can satisfy leakage rules while leaving visibly different density and coverage patterns.

\subsection{Paper Experiment Protocol}
\label{app:paper_experiment_protocol}

\subsubsection{Scope of the reported experiments}
\label{app:experiment_scope}

The experiments reported in the paper are paper-only public train/public validation studies. They are not official leaderboard submissions and do not use the sealed hidden validation labels. This distinction matters: the experiments are intended to demonstrate that NanoFold exposes interpretable training signals, not to claim competition performance. All reported learning curves in the core paper use the public validation split.

The core manuscript figures use the following analysis panels:
\begin{itemize}
\item \textbf{Scaling:} completed tiny and medium minAlphaFold2 runs under the corrected AF2-style default training recipe.
\item \textbf{FAPE policy:} medium-model backbone-FAPE clamp/unclamp policy ablations.
\item \textbf{Recycling policy:} medium-model recycling-depth and fixed-vs-sampled recycling ablations.
\item \textbf{Representative ablations:} a compact cross-ablation panel containing the medium default, fully unclamped FAPE, no fine-tune loss, fixed-four recycling, and the best combined setting.
\end{itemize}
Other exploratory and diagnostic runs are not included in the core production paper figures described here.

\subsubsection{Common data and training setup}
\label{app:common_training_setup}

All core training runs use the same public NanoFold train and validation splits:
\[
|T| = 10{,}000, \qquad |V_{\mathrm{pub}}| = 1{,}000.
\]
The hidden validation split is disabled for these paper-only runs. Inputs are cropped to 256 residues, with random crops during training and center crops during validation. Training MSA rows are sampled randomly; validation uses the top MSA rows. Unless explicitly ablated, runs use MSA depth 192, extra MSA depth 64, batch size 1, gradient accumulation over 8 microbatches, Adam with learning rate $10^{-3}$, $\beta_1=0.9$, $\beta_2=0.999$, $\epsilon=10^{-6}$, no weight decay, global gradient clipping at 0.1, and no mixed precision.

Every core run is trained for 30{,}000 optimizer steps. With batch size 1 and 8-step gradient accumulation, this corresponds to
\[
    30{,}000 \times 8 = 240{,}000
\]
training samples. We evaluate public validation every 3{,}000 optimizer steps and save checkpoints at the same interval. The checkpoint set used for curves is
\[
0, 3000, 6000, 9000, 12000, 15000, 18000, 21000, 24000, 27000, 30000.
\]
All curves in the core paper are therefore directly comparable in optimizer-step and sample-budget units.

Table~\ref{tab:common_hyperparams} summarizes the shared configuration. All stochastic runs use seed 0.

\begin{table}[h]
\centering
\caption{\textbf{Shared training configuration for core public-validation experiments.}}
\label{tab:common_hyperparams}
\small
\begin{tabular}{ll}
\toprule
Setting & Value \\
\midrule
Training chains & 10{,}000 public training chains \\
Validation chains & 1{,}000 public-validation chains \\
Hidden validation & Not used in paper-only experiments \\
Crop length & 256 residues \\
Training crop & Random contiguous crop \\
Validation crop & Center crop \\
MSA rows & 192 primary MSA rows, 64 extra MSA rows \\
MSA sampling & Random rows during training, top rows during validation \\
Microbatch size & 1 chain \\
Gradient accumulation & 8 microbatches \\
Effective batch size & 8 chains per optimizer step \\
Optimizer & Adam \\
Learning rate & $10^{-3}$ \\
Adam coefficients & $\beta_1=0.9$, $\beta_2=0.999$, $\epsilon=10^{-6}$ \\
Weight decay & 0 \\
Gradient clipping & Global norm clipped to 0.1 \\
Mixed precision & Disabled \\
Training length & 30{,}000 optimizer steps, or 240{,}000 samples \\
Evaluation cadence & Every 3{,}000 optimizer steps \\
Warmup & 333 optimizer steps \\
Learning-rate decay & Factor 0.95 at step 16{,}695 \\
Default fine-tune phase & Starts at step 26{,}088; ramps over 2{,}250 steps \\
Default fine-tune LR scale & 0.5 after the fine-tune boundary \\
\bottomrule
\end{tabular}
\end{table}

\subsubsection{Model profiles}
\label{app:model_profiles}

The experiments use minAlphaFold2 profiles derived from AlphaFold-style components but reduced to make repeated small-data training feasible. Table~\ref{tab:model_profiles} summarizes the profiles that appear in the core figures. The medium profile is the default ablation size. The tiny profile is included only in the scaling panel.

\begin{table}[h]
\centering
\caption{\textbf{minAlphaFold2 profiles used in core figures.} Parameter counts are measured by the NanoFold runner.}
\label{tab:model_profiles}
\begin{tabular}{lrrr}
\toprule
Profile & Parameters & Evoformer blocks & Default max recycles \\
\midrule
tiny   & 88{,}898    & 1 & 1 \\
medium & 3{,}106{,}642 & 4 & 2 \\
\bottomrule
\end{tabular}
\end{table}

The medium profile uses MSA channel 128, single channel 192, pair channel 64, four Evoformer blocks, a four-layer structure module, and eight IPA heads. The tiny profile uses MSA channel 32, single channel 32, pair channel 16, one Evoformer block, a two-layer structure module, and four IPA heads.

\subsubsection{Learning-rate and fine-tuning schedule}
\label{app:schedule_details}

The schedule follows the AlphaFold two-stage recipe~\cite{jumper2021highly,ahdritz2024openfold}
scaled to the 30{,}000-step paper budget. For the default schedule, the initial objective is used until step 26{,}088. Fine-tuning begins at step 26{,}088 and ramps over 2{,}250 steps, becoming fully active at step 28{,}338. The learning rate warms up for 333 steps, decays by a factor of 0.95 at step 16{,}695, and is multiplied by 0.5 after the fine-tuning boundary. The no-fine-tune ablation sets the fine-tune start to the final step and keeps the initial loss active throughout all optimizer updates.

\subsubsection{Training loss}
\label{app:loss_details}

The initial loss is the AlphaFold-style supervised objective~\cite{jumper2021highly,ahdritz2024openfold}
\[
\begin{aligned}
\mathcal{L}_{\mathrm{init}}
= {} &
0.5\,\mathcal{L}_{\mathrm{aux\text{-}bbFAPE}}
+ 0.5\,\mathcal{L}_{\mathrm{allatomFAPE}}
+ \mathcal{L}_{\mathrm{torsion}} \\
&+ 0.3\,\mathcal{L}_{\mathrm{distogram}}
+ 2.0\,\mathcal{L}_{\mathrm{maskedMSA}}
+ 0.01\,\mathcal{L}_{\mathrm{pLDDT}} .
\end{aligned}
\]
Here $\mathcal{L}_{\mathrm{aux\text{-}bbFAPE}}$ is the per-structure-module-iteration backbone FAPE, $\mathcal{L}_{\mathrm{allatomFAPE}}$ is the final all-atom FAPE term, $\mathcal{L}_{\mathrm{torsion}}$ includes the torsion-angle and angle-normalization terms, $\mathcal{L}_{\mathrm{distogram}}$ is the C$\beta$-C$\beta$ distance-bin cross entropy, $\mathcal{L}_{\mathrm{maskedMSA}}$ is the BERT-style MSA reconstruction loss, and $\mathcal{L}_{\mathrm{pLDDT}}$ is the pLDDT confidence-head loss.

After the fine-tuning ramp is fully active, the fine-tuning objective is
\[
    \mathcal{L}_{\mathrm{ft}}
    =
    \mathcal{L}_{\mathrm{init}}
    + 1.0\,\mathcal{L}_{\mathrm{viol}}
    + 0.01\,\mathcal{L}_{\mathrm{exp}}
    + 0.1\,\mathcal{L}_{\mathrm{PAE}},
\]
where $\mathcal{L}_{\mathrm{viol}}$ is the structural violation loss, $\mathcal{L}_{\mathrm{exp}}$ is the experimentally resolved atom loss, and $\mathcal{L}_{\mathrm{PAE}}$ is the predicted-aligned-error/TM head loss. During the ramp interval, the runner blends the initial and fine-tuning losses and logs the ramp weight. All component losses, weighted component losses, train loss, validation loss, public validation lDDT-C$\alpha$, RMSD-C$\alpha$, and FoldScore components are saved when available.

\subsubsection{FAPE clamp/unclamp policies}
\label{app:fape_policies}

Let $\mathcal{L}_{\mathrm{bbFAPE}}^{\mathrm{clamp}}$ denote backbone FAPE with the 10\AA{} distance clamp and $\mathcal{L}_{\mathrm{bbFAPE}}^{\mathrm{unclamp}}$ denote the unclamped backbone FAPE. The implementation writes the active clamp weight as $w$ and evaluates
\[
    w\,\mathcal{L}_{\mathrm{bbFAPE}}^{\mathrm{clamp}}
    +
    (1-w)\,\mathcal{L}_{\mathrm{bbFAPE}}^{\mathrm{unclamp}}.
\]
Side-chain/all-atom FAPE remains clamped. The core paper compares the following policies:
\begin{itemize}
\item \textbf{AF2 default / batchwise 90/10:} training samples a scalar $w \in \{0,1\}$ per optimizer step with $\Pr(w=1)=0.9$; validation uses the deterministic expectation $w=0.9$.
\item \textbf{Soft mix 90/10:} training and validation always use $w=0.9$, directly optimizing the expectation of the clamped/unclamped mixture.
\item \textbf{Samplewise 90/10 and 50/50:} training samples $w$ independently per example with clamped probability 0.9 or 0.5; validation uses the corresponding deterministic expectation.
\item \textbf{Fully unclamped:} training and validation use $w=0$.
\item \textbf{Unclamp at fine-tune:} training is fully clamped before the fine-tuning boundary and fully unclamped after the fine-tuning boundary.
\end{itemize}

\subsubsection{Recycling policies}
\label{app:recycling_policies}

The AF2-style default samples the number of training recycles uniformly from $1,\ldots,N_{\max}$ and evaluates deterministically at $N_{\max}$. Thus the medium default samples 1 or 2 recycles during training and evaluates at 2 recycles. The recycling sweep sets $N_{\max}\in\{2,4,6,8\}$ with the same sampled training rule and fixed-max evaluation rule. The explicit fixed-four ablation trains and evaluates with exactly 4 recycles, without train-time recycle sampling.

\subsubsection{Core run definitions}
\label{app:core_run_definitions}

Table~\ref{tab:core_run_definitions} gives the full experimental definition for every run used in the core public-validation learning-curve figures. ``Sampled'' recycling means that the number of training recycles is sampled uniformly from $1,\ldots,N_{\max}$, while validation uses $N_{\max}$. ``Fixed'' means the same recycle count is used during both training and validation. Unless noted otherwise, the fine-tune schedule is the default two-stage schedule in Appendix~\ref{app:schedule_details}.

\begin{table}[h]
\centering
\caption{\textbf{Run definitions for the core ablation figures.}}
\label{tab:core_run_definitions}
\scriptsize
\begin{tabular}{lllll}
\toprule
Run & Profile & Training recycles & Validation recycles & Backbone FAPE / loss schedule \\
\midrule
tiny AF2 default & tiny & sampled 1 & 1 & batchwise 90/10; default fine-tune \\
medium AF2 default & medium & sampled 1..2 & 2 & batchwise 90/10; default fine-tune \\
\midrule
FAPE batchwise 90/10 & medium & sampled 1..2 & 2 & batchwise 90/10; default fine-tune \\
FAPE soft mix 90/10 & medium & sampled 1..2 & 2 & deterministic 90/10 mix; default fine-tune \\
FAPE samplewise 90/10 & medium & sampled 1..2 & 2 & samplewise 90/10; default fine-tune \\
FAPE samplewise 50/50 & medium & sampled 1..2 & 2 & samplewise 50/50; default fine-tune \\
FAPE fully unclamped & medium & sampled 1..2 & 2 & fully unclamped; default fine-tune \\
FAPE unclamp at fine-tune & medium & sampled 1..2 & 2 & clamped before fine-tune, unclamped after \\
\midrule
one cycle & medium & fixed 1 & 1 & batchwise 90/10; default fine-tune \\
sampled 1..4 recycles & medium & sampled 1..4 & 4 & batchwise 90/10; default fine-tune \\
sampled 1..6 recycles & medium & sampled 1..6 & 6 & batchwise 90/10; default fine-tune \\
sampled 1..8 recycles & medium & sampled 1..8 & 8 & batchwise 90/10; default fine-tune \\
fixed 4 recycles & medium & fixed 4 & 4 & batchwise 90/10; default fine-tune \\
\midrule
no fine-tune loss & medium & sampled 1..2 & 2 & batchwise 90/10; initial loss for all steps \\
fixed4 + unclamped + no FT & medium & fixed 4 & 4 & fully unclamped; initial loss for all steps \\
\bottomrule
\end{tabular}
\end{table}

\subsection{Core Experimental Results}
\label{app:core_results}

\begin{figure}[htbp]
\centering
\includegraphics[width=\linewidth]{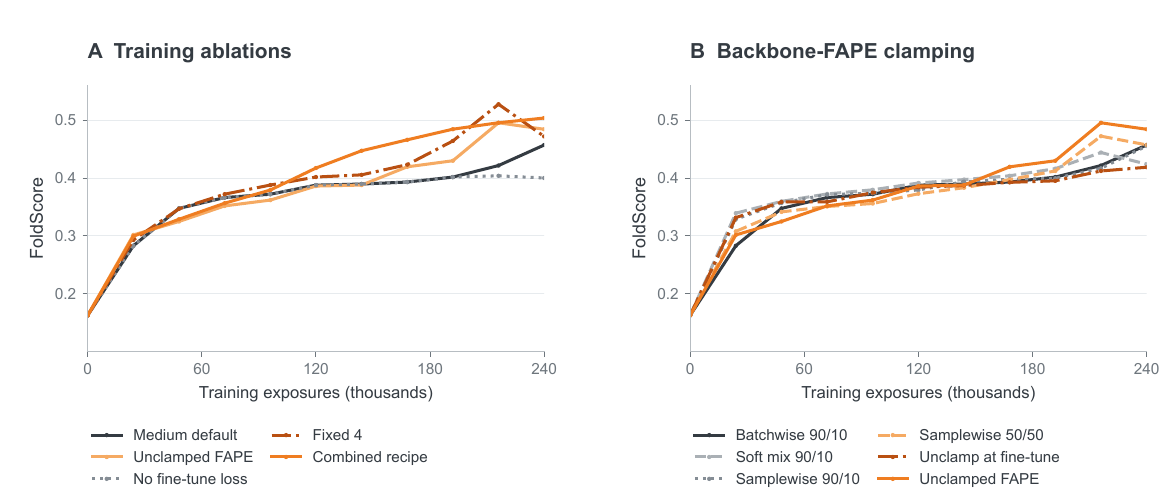}
\caption{\textbf{Medium-model training ablations.} (a) Recycling and loss changes under the same 240{,}000-example training budget. The combined setting uses four cycles, unclamped backbone FAPE, and the initial loss throughout training. (b) Backbone-FAPE clamping policies evaluated on the same public-validation set.}
\label{fig:ablations_combined}
\end{figure}

Table~\ref{tab:core_public_val_results} lists all runs used by the core public-validation learning-curve figures. The final public validation lDDT-C$\alpha$ and RMSD-C$\alpha$ values are the last points plotted in the manuscript curves. We report lDDT-C$\alpha$ and RMSD-C$\alpha$ because these quantities are available for every core run and because the manuscript learning curves use lDDT-C$\alpha$ consistently across all ablations.

\begin{table}[ht]
\centering
\caption{\textbf{Core paper public-validation runs.} All runs use 30{,}000 optimizer steps and 240{,}000 training samples. Wall time is measured by the Runpod H100 runner.}
\label{tab:core_public_val_results}
\scriptsize
\begin{tabular}{llrrr}
\toprule
Run & Main difference from medium default & lDDT-C$\alpha$ & RMSD-C$\alpha$ & H100 h \\
\midrule
tiny AF2 default & tiny profile, max recycle 1 & 0.235 & 25.35 & 10.02 \\
medium AF2 default & medium profile, sampled 1..2 recycles, batchwise FAPE & 0.293 & 19.56 & 15.75 \\
\midrule
FAPE batchwise 90/10 & AF2-default comparator & 0.293 & 19.56 & 16.55 \\
FAPE soft mix 90/10 & deterministic 90/10 FAPE mixture & 0.286 & 18.13 & 16.43 \\
FAPE samplewise 90/10 & per-example stochastic 90/10 FAPE & 0.305 & 18.36 & 17.97 \\
FAPE samplewise 50/50 & per-example stochastic 50/50 FAPE & 0.385 & 12.71 & 16.84 \\
FAPE fully unclamped & unclamped backbone FAPE throughout & 0.450 & 10.54 & 15.72 \\
FAPE unclamp at fine-tune & unclamp only after fine-tune boundary & 0.319 & 15.85 & 16.63 \\
\midrule
one cycle & no iterative recycling & 0.270 & 20.28 & 10.09 \\
sampled 1..4 recycles & max/eval recycle 4, sampled train recycles & 0.291 & 20.03 & 19.53 \\
sampled 1..6 recycles & max/eval recycle 6, sampled train recycles & 0.302 & 19.10 & 22.04 \\
sampled 1..8 recycles & max/eval recycle 8, sampled train recycles & 0.313 & 16.39 & 23.47 \\
fixed 4 recycles & fixed train/eval 4 recycles & 0.324 & 14.54 & 19.28 \\
\midrule
no fine-tune loss & initial objective for all 30k steps & 0.413 & 12.66 & 17.90 \\
fixed4 + unclamped + no FT & fixed 4 recycles, fully unclamped FAPE, no fine-tune & 0.534 & 7.74 & 23.38 \\
\bottomrule
\end{tabular}
\end{table}

\paragraph{Interpretation of the core runs.}
The scale panel shows that NanoFold is learnable and not saturated: medium improves over tiny under the same data and sample budget. The FAPE panel isolates the largest objective-level signal in these experiments. Fully unclamped backbone FAPE substantially improves both lDDT-C$\alpha$ and RMSD-C$\alpha$, while partial unclamping gives intermediate behavior. The recycling panel shows a modest but coherent benefit from using more recycles, with fixed-four recycling outperforming sampled-four under this small-data setup. The representative panel combines these observations and shows that the strongest observed setting among the core experiments is the medium model with fixed four-cycle recycling, fully unclamped backbone FAPE, and no fine-tuning-loss phase.

\subsection{Supplementary lDDT and loss-component trajectories}
\label{app:loss_lddt_trajectories}

The main text reports FoldScore curves because FoldScore is the benchmark-level
aggregate metric. For transparency, this appendix also reports the corresponding
public-validation lDDT-C$\alpha$ curves and the per-run training loss-component
trajectories for the ablations discussed in Section~\ref{sec:experiments}. The
lDDT-C$\alpha$ panels use the same checkpoint set as the FoldScore panels. The
loss-component panels show the logged supervised objective terms for each run,
which helps distinguish early optimization effects from changes that appear near
the fine-tuning boundary or final checkpoint.

\begin{figure}[p]
\centering
\includegraphics[width=\linewidth]{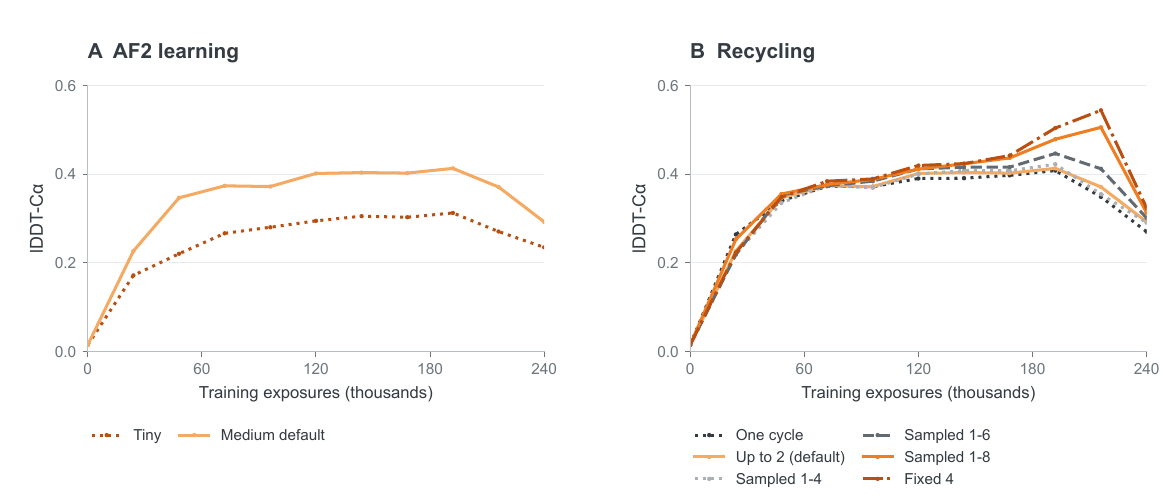}
\caption{\textbf{Supplementary public-validation lDDT-C$\alpha$ curves for scaling and recycling.} These are the lDDT-C$\alpha$ counterparts to the FoldScore scaling and recycling curves in the main text.}
\label{fig:appendix_lddt_scaling_recycling}
\end{figure}

\begin{figure}[p]
\centering
\includegraphics[width=\linewidth]{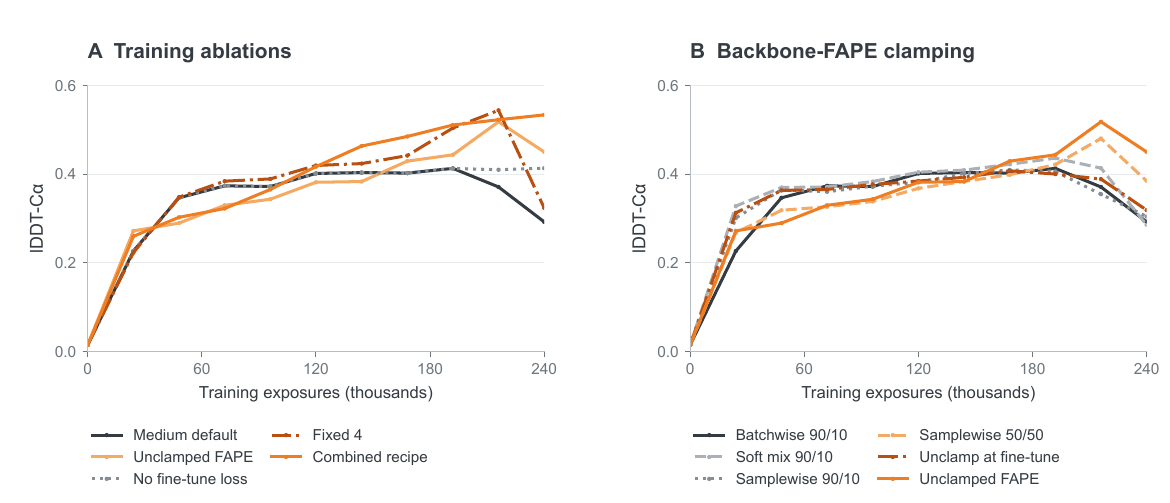}
\caption{\textbf{Supplementary public-validation lDDT-C$\alpha$ curves for objective ablations.} The ranking is consistent with the FoldScore curves: fully unclamped backbone FAPE, removing the fine-tuning loss phase, and the combined fixed-four/unclamped/no-fine-tune setting produce the strongest lDDT-C$\alpha$ gains.}
\label{fig:appendix_lddt_objectives}
\end{figure}

\begin{figure}[p]
\centering
\includegraphics[width=\linewidth]{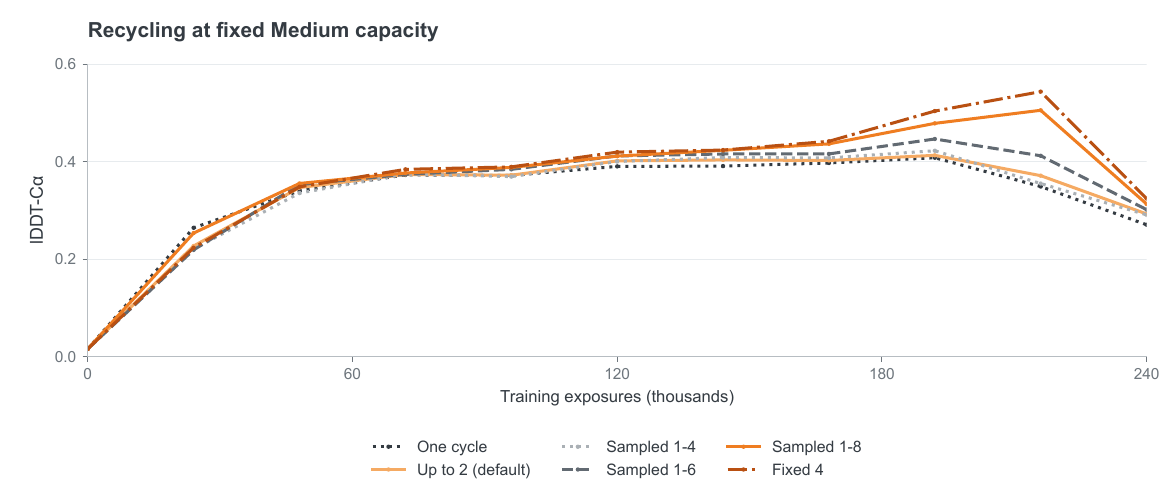}
\caption{\textbf{Supplementary public-validation lDDT-C$\alpha$ curves for recycling policy.} Recycling depth affects lDDT-C$\alpha$ in the same direction as FoldScore, with the fixed-four recycle setting outperforming sampled-four recycling under the 240{,}000-sample public-validation study.}
\label{fig:appendix_lddt_recycling}
\end{figure}

\begin{figure}[p]
\centering
\includegraphics[width=\linewidth]{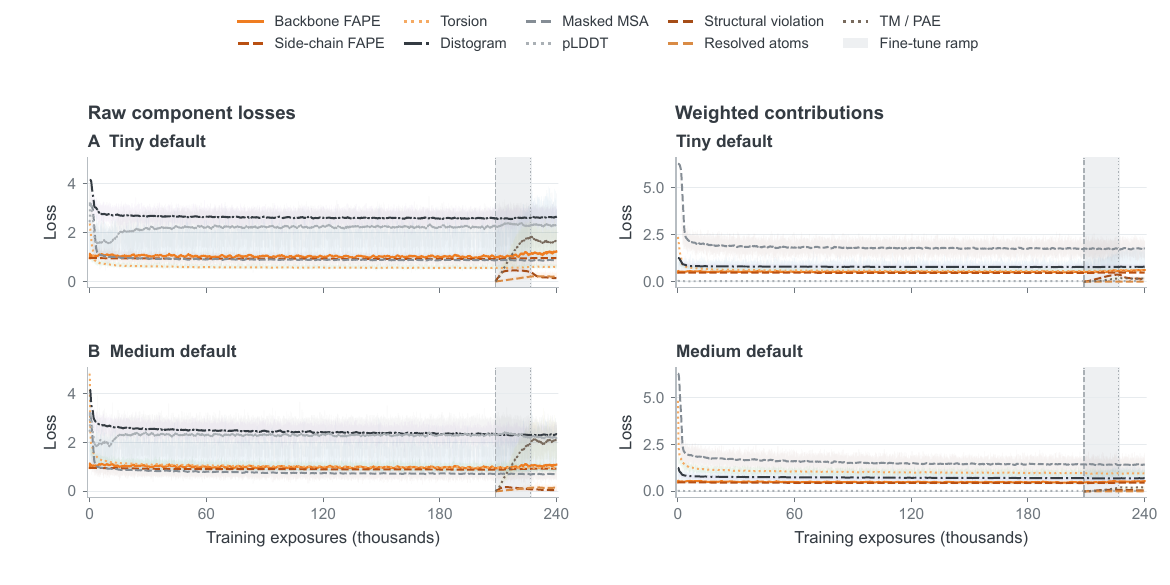}
\caption{\textbf{Loss-component trajectories for the scaling runs.} Both profiles use the same AF2-style default recipe; the medium profile converts the same fixed data budget into stronger validation structure learning. Left and right columns show raw component losses and weighted contributions, respectively. Faint traces show the recorded losses, and darker lines retain the original smoothing. Shading marks the fine-tuning ramp where active.}
\label{fig:appendix_loss_scaling}
\end{figure}

\begin{figure}[p]
\centering
\includegraphics[width=\linewidth]{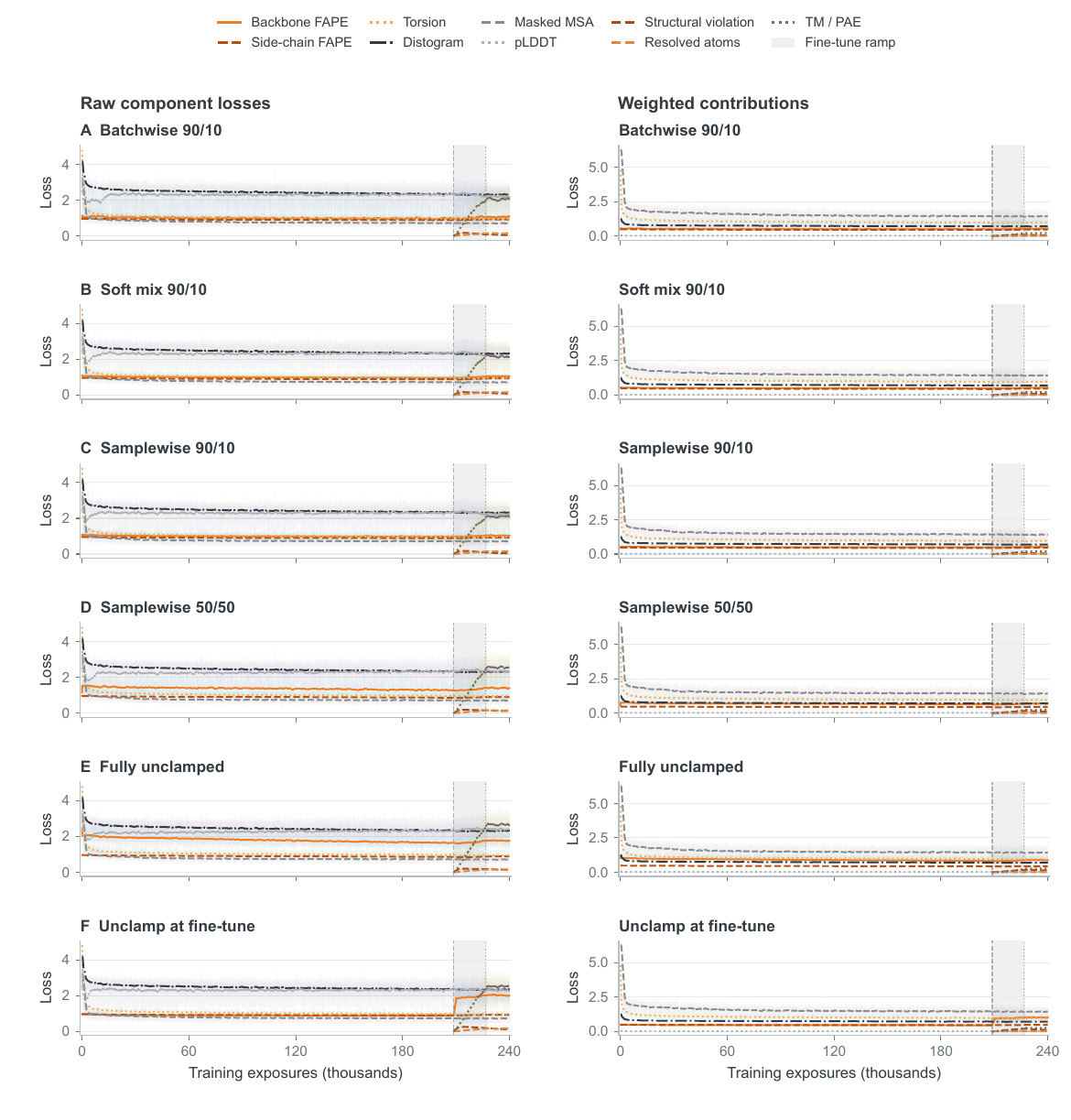}
\caption{\textbf{Loss-component trajectories for backbone-FAPE clamping policies.} These panels show how the clamped/unclamped backbone-FAPE choice changes the supervised objective components underlying the validation curves in Figures~\ref{fig:appendix_lddt_objectives} and~\ref{fig:ablations_combined}. Left and right columns show raw component losses and weighted contributions, respectively. Faint traces show the recorded losses, and darker lines retain the original smoothing. Shading marks the fine-tuning ramp where active.}
\label{fig:appendix_loss_fape_policy}
\end{figure}

\begin{figure}[p]
\centering
\includegraphics[width=\linewidth]{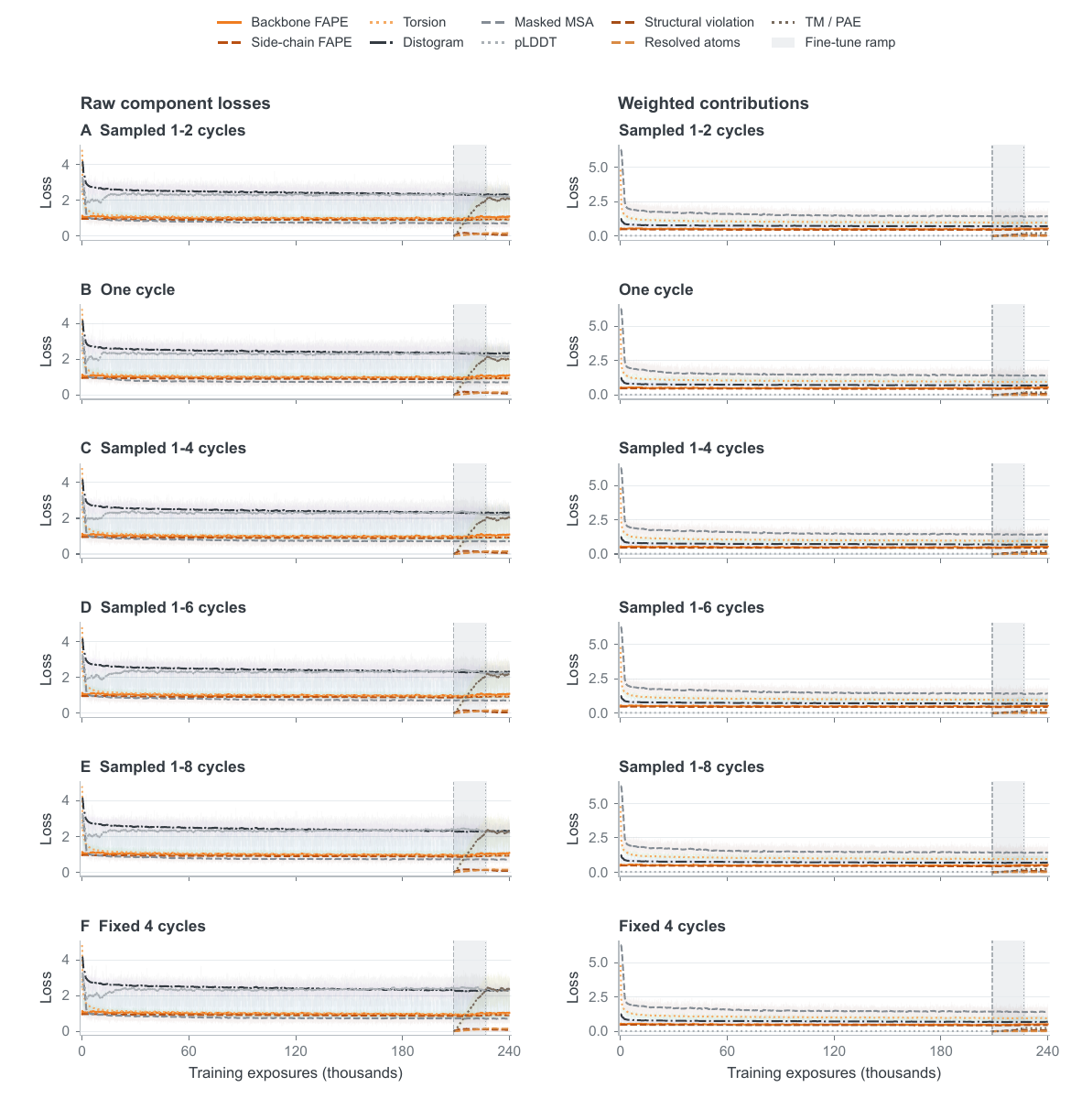}
\caption{\textbf{Loss-component trajectories for recycling-policy ablations.} The loss traces complement the validation lDDT-C$\alpha$ curves by showing the supervised terms for the same medium-model recycle sweep. Left and right columns show raw component losses and weighted contributions, respectively. Faint traces show the recorded losses, and darker lines retain the original smoothing. Shading marks the fine-tuning ramp where active.}
\label{fig:appendix_loss_recycling_policy}
\end{figure}

\begin{figure}[p]
\centering
\includegraphics[width=\linewidth]{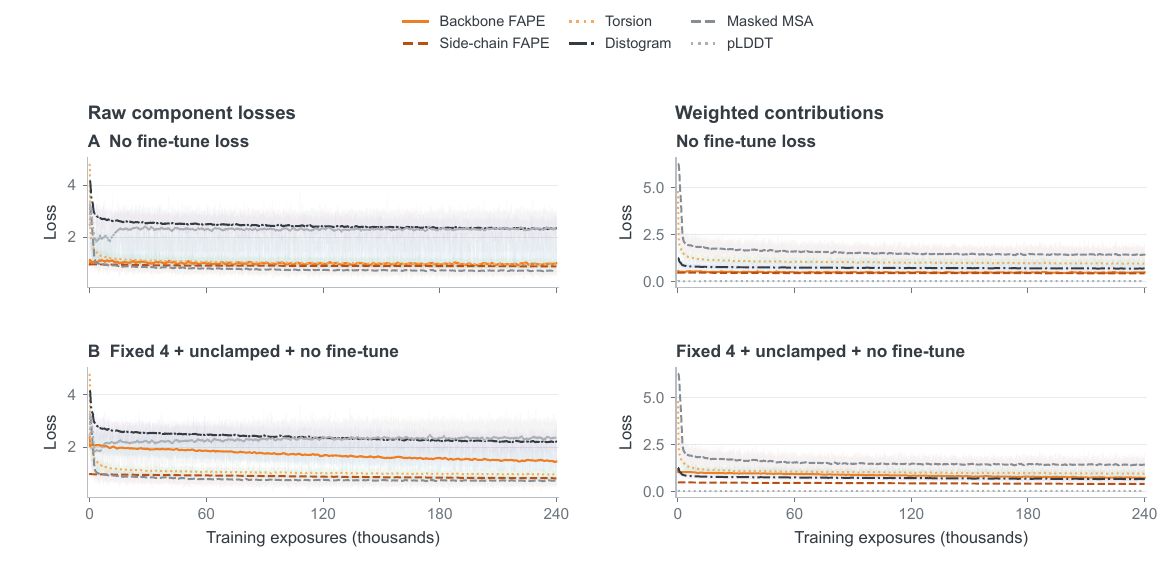}
\caption{\textbf{Loss-component trajectories for the loss-schedule and combined ablations.} The no-fine-tune run keeps the initial objective active for all 30{,}000 optimizer steps, while the combined run pairs that schedule with fixed-four recycling and fully unclamped backbone FAPE. Left and right columns show raw component losses and weighted contributions, respectively. Faint traces show the recorded losses, and darker lines retain the original smoothing. Shading marks the fine-tuning ramp where active.}
\label{fig:appendix_loss_schedule_combo}
\end{figure}

\subsection{Qualitative Structure Examples}
\label{app:structure_examples}

The two manuscript structure figures are generated from public-validation chains only. Predictions are Kabsch-aligned~\cite{kabsch1976solution} to the ground-truth structure using valid C$\alpha$ atoms before rendering. Experimental structures are shown in gray, minAlphaFold2 Tiny in burnt orange, and minAlphaFold2 Medium in orange.

\begin{figure}[htbp]
\centering
\includegraphics[width=\linewidth]{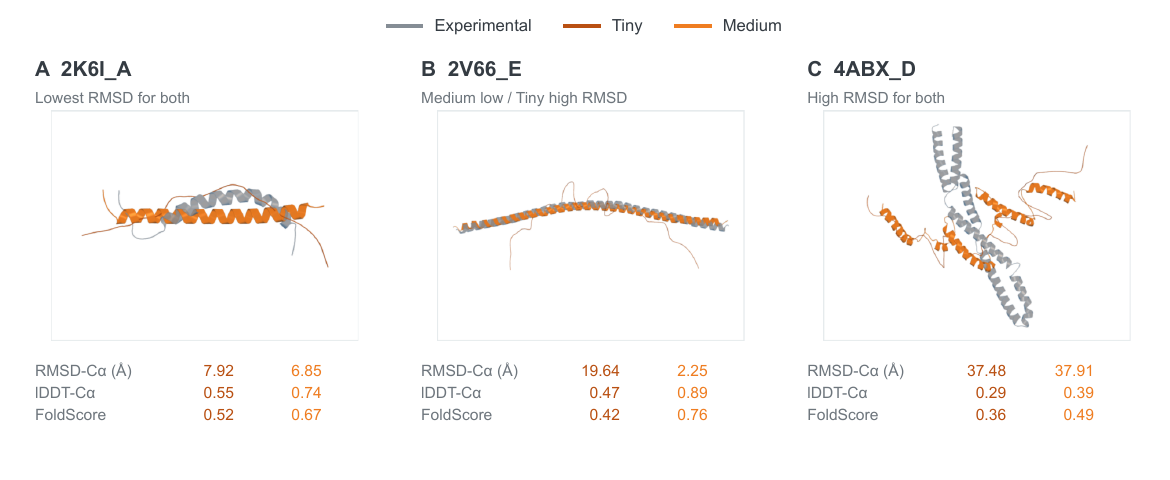}
\caption{\textbf{RMSD-selected public-validation structure examples.} Ground truth, tiny prediction, and medium prediction are aligned on valid C$\alpha$ atoms.}
\label{fig:rmsd_triptych}
\end{figure}

\paragraph{RMSD-selected triptych.}
The triptych in Figure~\ref{fig:rmsd_triptych} selects three public-validation chains using aligned C$\alpha$ RMSD: one where both tiny and medium have comparatively low RMSD, one where medium has low RMSD and tiny has high RMSD, and one where both have high RMSD. The selected chains are 2k6i\_A, 2v66\_E, and 4abx\_D.

\begin{figure}[htbp]
\centering
\includegraphics[width=\linewidth]{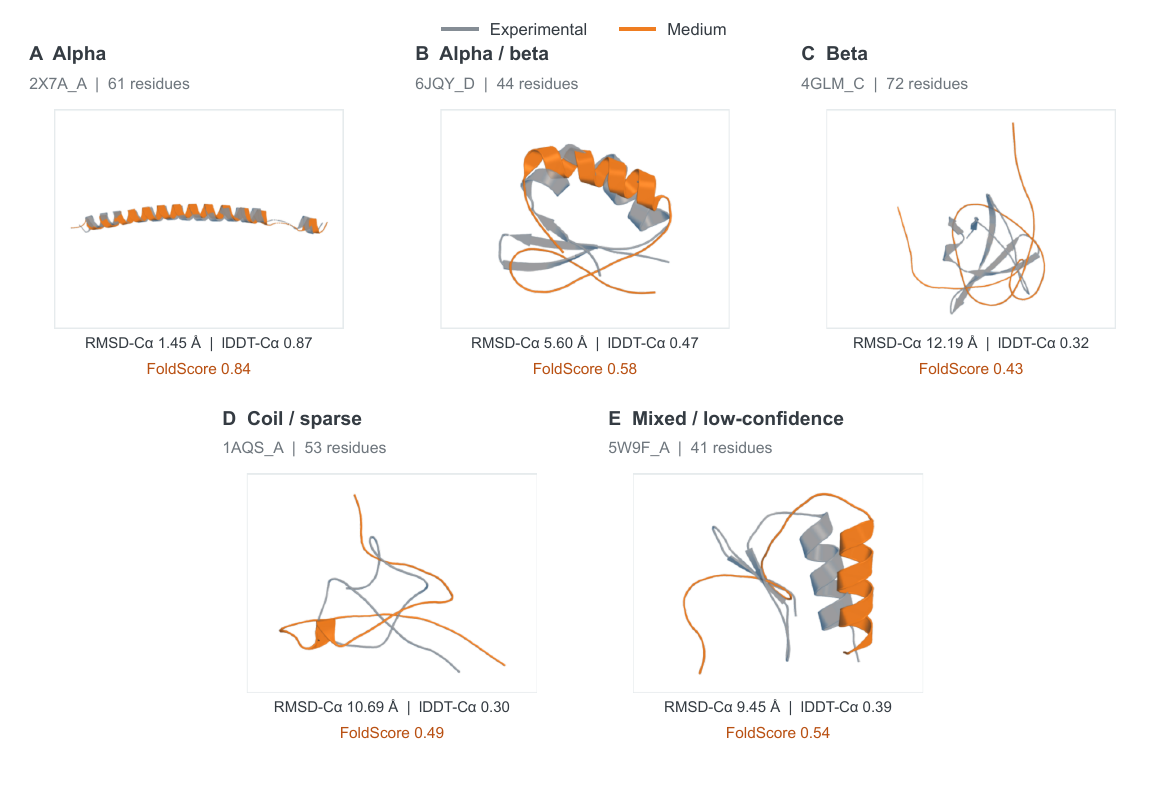}
\caption{\textbf{Representative public-validation examples by secondary-structure split bucket.} Examples are chosen for visual representativeness within the split bucket rather than for best RMSD.}
\label{fig:ss_representatives}
\end{figure}

\paragraph{Secondary-structure representatives.}
The secondary-structure figure in Figure~\ref{fig:ss_representatives} is not a best-RMSD panel. It is a representative visualization panel. We first used the split metadata bucket, then used PyMOL DSS assignment on the ground-truth PDBs to choose examples whose rendered cartoons visibly match the intended class. The selected public-validation chains are 2x7a\_A (alpha), 6jqy\_D (alpha/beta), 4glm\_C (beta), 1aqs\_A (coil/sparse), and 5w9f\_A (mixed low-confidence).

\subsection{Compute and Artifact Accounting}
\label{app:compute}

All core runs were executed on Runpod pods with NVIDIA H100 80GB HBM3 GPUs, PyTorch 2.8.0+cu128, CUDA 12.8, and cuDNN 91002. The 15 unique runs in Table~\ref{tab:core_public_val_results} consumed 261.6 measured H100-hours. At the observed H100 price of \$2.99/hour, the core-figure runs cost approximately \$782. Additional exploratory runs, including full-scale restarts, SimplexFold, Muon, interaction ablations, and legacy controls, were excluded from the core figures. Across complete tracked exploratory runs, measured wall time summed to approximately 375.1 H100-hours.

The largest individual core medium run was the sampled 1..8 recycle experiment at 23.47 H100-hours, which cost \$70.18. The shortest core run was the tiny scaling run at 10.02 H100-hours, which cost \$29.96.

\clearpage
\FloatBarrier
\section{Glossary and notation}
\label{app:glossary}

This glossary defines the biological, modeling, and evaluation terms used in the paper. Definitions of training policies and metric components refer to the NanoFold implementations described in Sections~\ref{sec:benchmark}--\ref{sec:data} and Appendix~\ref{app:paper_experiment_protocol}.

\subsection{Protein structures and sequence inputs}

\paragraph{Residue and protein chain.} A residue is one amino-acid unit in a protein. A chain is an ordered sequence of residues connected by peptide bonds. A NanoFold example pairs one chain's sequence with its observed atomic coordinates; some atoms or residues may be unresolved in the experiment.

\paragraph{PDB entry and biological assembly.} The Protein Data Bank (PDB) archives experimentally determined structures. A PDB entry is one deposited record and can contain several protein chains, nucleic acids, ligands, or other molecules. A biological assembly describes the molecules that form a functional complex and can differ from the contents of the deposited coordinate model~\citep{wwpdb2019pdb,burley2021rcsb}. NanoFold groups chains from the same PDB entry when constructing splits.

\paragraph{Single-chain prediction, monomer, complex, and ligand.} Single-chain prediction produces coordinates for one protein chain. This does not imply that the protein functions alone as a monomer. A chain may come from a complex with other proteins or molecules. A ligand is a molecule bound to a protein, such as a small molecule or ion. The current NanoFold task omits these interaction partners.

\paragraph{Backbone, side chain, and C$\alpha$.} The backbone is the repeating N--C$\alpha$--C framework of a protein, with its carbonyl oxygen atoms. A side chain is the residue-specific group attached to C$\alpha$, the alpha carbon. C$\beta$ is the first side-chain carbon when present. C$\alpha$-only metrics assess one coordinate per residue and do not measure side-chain placement.

\paragraph{Secondary structure and domain.} Secondary structure describes local backbone arrangements, including alpha helices and beta sheets. A domain is a structural unit within a protein; a chain may contain several domains. CATH (Class, Architecture, Topology, Homologous superfamily), SCOPe (Structural Classification of Proteins---extended), and ECOD (Evolutionary Classification of protein Domains) organize domains using structural and evolutionary relationships~\citep{sillitoe2021cath,chandonia2022scope,cheng2014ecod}. A coarse category from these resources does not specify a complete fold or all domains in a chain.

\paragraph{Experimental resolution and missing coordinates.} Resolution, when reported, describes the spatial detail supported by the structure determination experiment; smaller values in angstroms indicate finer detail. One angstrom (\AA{}) is $10^{-10}$ meters. Missing coordinates indicate atoms that were not resolved, rather than atoms at zero position. PDBx/mmCIF is the structured file format used to store coordinates and associated metadata~\citep{westbrook2022pdbx}.

\paragraph{Atom14 and resolved-atom mask.} Atom14 stores up to 14 non-hydrogen atom positions per residue, with atom identities determined by residue type~\citep{jumper2021highly,ahdritz2024openfold}. Unused slots and unresolved atoms are masked. The resolved-atom mask specifies which experimental coordinates can contribute to supervision or evaluation. Here, all-atom14 refers to the represented heavy atoms, without hydrogens or interaction partners.

\paragraph{Multiple sequence alignment (MSA).} An MSA arranges related sequences in rows so that columns align corresponding residue positions. Conservation and patterns of variation across columns provide information about protein structure~\citep{jumper2021highly}. MSA depth is the number of sequences in the alignment. NanoFold uses provided MSA features rather than retrieving additional sequences during an official run.

\paragraph{Effective MSA depth.} Effective MSA depth summarizes the diversity of an alignment after accounting for sequence redundancy. Many nearly identical rows contribute less additional evolutionary information than the same number of diverse related sequences. Its numerical value depends on the weighting or clustering rule. It differs from both the raw number of MSA rows and the computational depth of a model.

\paragraph{OpenProteinSet and UniRef90.} OpenProteinSet supplies precomputed protein alignments and associated data for structure-model training~\citep{ahdritz2024openproteinset}. UniRef90 groups UniProt sequences at a 90\% sequence-identity threshold and is a source for the alignments used here~\citep{suzek2015uniref}. Its 90\% threshold is separate from the MMseqs2 settings used for NanoFold split construction.

\subsection{Dataset construction and coverage}

\paragraph{Sequence identity, alignment coverage, and homology.} Sequence identity is the fraction of compared aligned positions containing the same amino acid. Alignment coverage measures how much of a sequence is included in an alignment. Homology means shared evolutionary ancestry; it is not itself a percentage. Sequence similarity is evidence for relatedness but is not a complete description of structural similarity.

\paragraph{MMseqs2 cluster and assignment unit.} MMseqs2 is a sequence-search and clustering tool~\citep{steinegger2017mmseqs2}. NanoFold connects chains that share an assigned sequence cluster or a PDB entry. Each connected component, including chains linked indirectly through other chains, forms one assignment unit. Units are kept intact across splits. The 30\% identity and 80\% coverage clustering settings do not imply a verified pairwise identity ceiling for every pair of chains in different splits.

\paragraph{Leakage and split disjointness.} Leakage occurs when information available during training or development makes evaluation easier in a way that undermines the intended test of generalization. Closely related chains and multiple chains from the same deposited structure can create such dependencies. NanoFold prevents overlap of assigned MMseqs2 clusters and PDB entries across splits. These rules control the specified relationships; they do not establish that every form of evolutionary or structural relatedness has been removed.

\paragraph{Source pool, representative, and stratification.} The source pool contains chains that pass the eligibility checks. A representative is a selected chain from a connected assignment unit. Retaining one representative reduces redundancy but also reduces the number of examples drawn from heavily connected families. Stratification allocates units using metadata categories, or strata, to keep the splits comparable in composition. Metadata balance and coverage of the full protein universe are different properties.

\paragraph{Training, public validation, and sealed-hidden sets.} Training chains provide supervision for parameter fitting. Public-validation chains support model development and selection. The sealed-hidden set provides final evaluation with reference coordinates withheld from participants. Repeated exposure to a training chain counts toward the training budget but does not add a new unique protein.

\paragraph{ESM2 embedding and cosine distance.} ESM2 is a protein language model~\citep{lin2023evolutionary}. For the coverage analysis, residue representations are averaged to produce one 1280-dimensional vector per chain. Cosine distance compares vector directions, with smaller distances indicating more similar embeddings. ESM2 is used to audit the dataset; these pretrained embeddings are not inputs to the scratch-trained benchmark models.

\paragraph{UMAP and embedding regions.} Uniform Manifold Approximation and Projection (UMAP) maps high-dimensional vectors into a low-dimensional visualization~\citep{mcinnes2018umap}. Nearby points can reveal groups with similar embeddings, but distances, areas, and gaps in the two-dimensional plot need not preserve those of the original space. A labeled region is not by itself a confirmed protein family or evidence of leakage. The quantitative distance diagnostics use the original embedding space.

\paragraph{Nearest-training distance and density-normalized gap.} The nearest-training distance $r_T(x)$ is the smallest cosine distance from chain $x$ to a training-chain embedding. The local radius $\rho_k(x)$ is the distance to its $k$th nearest source-pool neighbor. Their ratio $g_{T,k}(x)=r_T(x)/\rho_k(x)$ expresses the gap to training relative to local spacing. A large ratio identifies a chain whose training neighbors are distant relative to its source-pool neighborhood. These distances describe representation in the dataset, not prediction accuracy.

\paragraph{Local coverage and coarse-region coverage.} Local coverage measures the fraction of chains with a training neighbor within a specified multiple of their local radius. Coarse-region coverage groups embeddings into regions and reports either the fraction of regions touched or the source-pool mass contained in touched regions. These summaries complement the UMAP visualization. Their formulas are given in Appendix~\ref{app:formulas}.

\paragraph{Jensen--Shannon divergence (JSD), total variation (TV), and bin deviation.} These measures compare distributions of categorical metadata. JSD compares each distribution with their shared average, TV is half the sum of absolute differences in category frequencies, and maximum bin deviation is the largest difference for any one category. Zero indicates matching frequencies. Small discrepancies do not establish that unmeasured properties are balanced.

\paragraph{Conditional randomization.} The randomization analysis generates alternative splits subject to the same eligibility, grouping, size, and stratification constraints. It compares the committed split's diagnostics with the resulting distribution. The 1{,}000 alternatives are dataset allocations, not 1{,}000 model-training runs. A typical diagnostic value shows that the chosen allocation is not unusual under this construction procedure.

\subsection{Models, training, and loss functions}

\paragraph{AF-style model and minAlphaFold2.} AF2-style and AF3-style refer to implementations based on design elements of AlphaFold2 and AlphaFold3~\citep{jumper2021highly,abramson2024accurate}. They do not denote the released pretrained AlphaFold systems. minAlphaFold2 is the reduced AF2-style reference implementation used for controlled NanoFold experiments. The AF2-style, AF3-style, and RFdiffusion-style models in this study are trained from scratch on the fixed NanoFold training set.

\paragraph{Evoformer, structure module, and IPA.} The Evoformer updates MSA representations and representations of residue pairs in AF2-style models. The structure module converts learned representations into coordinates. Invariant point attention (IPA) combines features with spatial relationships while respecting rotations and translations of the structure~\citep{jumper2021highly}. Blocks and channel widths describe the number and size of these learned transformations.

\paragraph{Parameter count and effective computational depth.} Parameter count measures the number of learned values in a model. Effective computational depth describes the sequence of transformations used to produce a prediction, including repeated passes through shared parameters. More recycling can increase this depth and computation without increasing parameter count. This use of depth is separate from effective MSA depth.

\paragraph{Recycling and cycle-count convention.} Recycling feeds intermediate representations and predicted coordinates back through the same parameterized network for refinement~\citep{jumper2021highly}. NanoFold's reported cycle counts include the first pass. One cycle therefore means one pass with no iterative recycling; four cycles mean the initial pass plus three refinement passes. For sampled training with maximum $N_{\max}$, the total cycle count is sampled uniformly from $1,\ldots,N_{\max}$ and evaluation uses $N_{\max}$. Fixed-four uses four total cycles during both training and evaluation.

\paragraph{Optimizer step, effective batch size, and training exposure.} An optimizer step updates model parameters using a batch of training examples. Effective batch size includes any examples accumulated before that update. A training exposure is one use of one example, including repeats. The standard 30{,}000-step run with effective batch size eight uses 240{,}000 exposures drawn from 10{,}000 unique training chains. Equal exposures do not imply equal computational cost across architectures.

\paragraph{Ablation and fine-tuning phase.} An ablation changes a specified model or training choice to measure its effect relative to a reference run. Here, the fine-tuning phase is a later phase of the same scratch-training run, with additional loss terms and a changed learning rate; it does not introduce pretrained weights or external data. The no-fine-tune ablation retains the initial objective for all updates.

\paragraph{Frame-aligned point error (FAPE).} FAPE compares predicted and reference atom positions after expressing them in corresponding residue-local coordinate frames~\citep{jumper2021highly}. This measures geometric agreement without depending on the overall rotation or translation of the protein. Backbone FAPE uses backbone frames and positions; the all-atom term also supervises the represented side-chain geometry.

\paragraph{Backbone-FAPE clamping.} Clamping caps each distance error entering backbone FAPE at a chosen threshold before averaging and normalization. NanoFold uses a 10\AA{} cap when clamping is active, limiting the contribution of larger errors. Batchwise sampling chooses one clamp policy for the whole batch; samplewise sampling chooses it separately for each example. A soft mixture directly combines clamped and unclamped losses. Fully unclamped in this paper refers to backbone FAPE only; side-chain/all-atom FAPE remains clamped. Appendix~\ref{app:loss_details} and the following policy definitions specify the objectives.

\paragraph{Torsion angle, distogram, and masked-MSA loss.} A torsion or dihedral angle describes rotation about a bond using four atoms. The torsion loss supervises these angles. A distogram predicts a probability distribution over distance bins for residue pairs. Masked-MSA loss trains the model to reconstruct masked amino-acid identities in the alignment. These auxiliary objectives supply supervision beyond direct coordinate errors~\citep{jumper2021highly}.

\paragraph{pLDDT, PAE, and structural-violation losses.} Predicted lDDT (pLDDT) estimates local structural confidence, while predicted aligned error (PAE) estimates positional error when structures are aligned on a specified residue. Both are model predictions of error or accuracy, unlike metrics computed against experimental coordinates. Structural-violation losses penalize implausible geometry such as bond distortions and steric overlaps~\citep{jumper2021highly,ahdritz2024openfold}.

\subsection{Evaluation metrics and uncertainty}

\paragraph{FoldScore.} FoldScore is NanoFold's fixed weighted average of eight structure-quality components. It combines global and local accuracy with geometric plausibility, with higher values indicating better agreement. The weights and prediction contract are given in Section~\ref{subsec:scoring}. It is inspired by CASP assessment but is not an official CASP ranking score. Component implementations operate on the supplied atom14 coordinates and masks.

\paragraph{GDT\_HA and RMSD.} High-accuracy global distance test (GDT\_HA) averages the fractions of C$\alpha$ atoms that can be brought within 0.5, 1, 2, and 4\AA{} of their reference positions by structural superposition~\citep{zemla2003lga}. Higher is better. Root-mean-square deviation (RMSD) is the square root of the mean squared coordinate error after alignment; lower is better. Kabsch alignment finds the rigid rotation and translation that minimize this squared error for matched coordinates~\citep{kabsch1976solution}.

\paragraph{lDDT and lDDT-C$\alpha$.} The local Distance Difference Test (lDDT) measures how well local interatomic distances are preserved, without global superposition~\citep{mariani2013lddt}. NanoFold reports an atom14 version and a C$\alpha$-only version. Higher scores indicate better agreement. A model can improve lDDT-C$\alpha$ while worsening side-chain geometry or clashes, so this metric and FoldScore need not rank models identically.

\paragraph{CAD, SG, and SC components.} The CAD-labeled component measures agreement of heavy-atom contact fractions, serving as a contact-preservation proxy inspired by contact-area assessment~\citep{olechnovic2013cad}; it does not compute geometric contact areas. SG is a SphereGrinder-style local-environment score based on superposing atoms in neighborhoods around each reference C$\alpha$. SC measures side-chain dihedral agreement for the first two eligible side-chain torsions, with weighting for burial and angle type. These are distinct aspects of local structure.

\paragraph{Clash, BB, and DipDiff components.} Clash measures steric overlap between eligible nonbonded heavy-atom pairs and maps it to a higher-is-better score inspired by MolProbity~\citep{chen2010molprobity}. It is not the full MolProbity score. BB measures backbone dihedral agreement. The DipDiff-inspired component compares local C$\alpha$/oxygen distance patterns in short backbone windows. Each component uses the atoms available under the evaluation mask.

\paragraph{Learning curve, checkpoint, and AUC.} A checkpoint is a saved model state at a specified training step or exposure count. A learning curve plots evaluation scores across checkpoints. Area under the curve (AUC) summarizes accuracy throughout training; NanoFold's fixed-budget ranking uses the budget-normalized trapezoidal expression in Section~\ref{subsec:tracks}. A model can obtain better AUC by learning earlier even when final scores are similar.

\paragraph{Target bootstrap and inference draw.} Target-bootstrap intervals resample evaluation chains with replacement and recompute a summary to describe uncertainty from the evaluated targets. They do not measure variation from rerunning training. An inference draw is one sampled prediction from a stochastic model for a given chain. Averaging several draws addresses prediction sampling, a separate source of variation from both target sampling and model training.

\subsection{Notation used in the paper}

\noindent\begin{tabularx}{\linewidth}{@{}l>{\raggedright\arraybackslash}X@{}}
\toprule
Symbol & Meaning \\
\midrule
$x$, $L_x$, $a_{1:L_x}$ & A chain, its residue count, and its amino-acid sequence. \\
$m_x$, $f_\theta$ & MSA features for chain $x$ and a model with learned parameters $\theta$. \\
$Y_x$, $\widehat{Y}_x$, $M_x$ & Experimental atom14 coordinates, predicted coordinates, and resolved-atom mask. \\
$B$, $L$ in tensor shapes & Batch size and padded residue length; predictions have shape $(B,L,14,3)$. \\
$B$, $s_k$, $F_k$ in AUC & Training-exposure budget, cumulative exposures at checkpoint $k$, and mean hidden FoldScore there. \\
$\mathcal{C}$, $G$, $u$, $z(u)$ & Eligible chains, their grouping graph, a connected assignment unit, and its metadata stratum. \\
$S$, $T$, $p_S$ & A split, the training split, and a split's categorical metadata distribution. \\
$\phi(x)$, $d_{\cos}$ & Mean-pooled ESM2 embedding and cosine distance. \\
$r_T(x)$, $\rho_k(x)$, $g_{T,k}(x)$ & Nearest-training distance, local source-pool radius, and their ratio. \\
$N_{\max}$, $w$ & Maximum total recycle-cycle count and weight on clamped backbone FAPE. \\
\bottomrule
\end{tabularx}

\end{document}